\documentclass[11pt,letterpaper]{article}
\usepackage[T1]{fontenc}
\usepackage[letterpaper,hmargin=1in,top=0.95in,bottom=0.97in,nohead]{geometry}
\usepackage{lmodern}
\usepackage{amsmath,amsthm,mathtools}
\usepackage{amssymb}
\usepackage{microtype,booktabs}
\usepackage[svgnames]{xcolor}
\usepackage[numbers,square]{natbib}
\usepackage[colorlinks=true,allcolors=black,citecolor=DarkBlue,bookmarksnumbered=true,bookmarksopen=true,bookmarksopenlevel=2,pdfencoding=auto]{hyperref}
\hypersetup{pdftitle={Distribution-free learning by ordinary SGD can require superpolynomial dimension in fixed features},
 pdfauthor={Zhengbin Chen, Yunsen Liang, Xinyu Wang},pdfsubject={Learning theory and dimension complexity}}
\newcommand{\paperref}[1]{\textcolor{DarkBlue}{\citep{#1}}}
\allowdisplaybreaks[1]
\newtheorem{theorem}{Theorem}
\newtheorem{lemma}{Lemma}[section]
\newtheorem{proposition}[lemma]{Proposition}
\theoremstyle{definition}
\newtheorem{definition}[lemma]{Definition}
\numberwithin{equation}{section}
\newcommand{\R}{\mathbb R}
\newcommand{\E}{\mathbb E}
\newcommand{\X}{\mathcal X_n}
\newcommand{\HH}{\mathcal H_n}
\newcommand{\sgn}{\operatorname{sign}}
\newcommand{\dc}{\operatorname{dc}}
\newcommand{\sr}{\operatorname{signrank}}
\newcommand{\HS}{\mathrm{HS}}
\newcommand{\Id}{\mathrm{Id}}
\newcommand{\one}{\mathbf 1}
\newcommand{\ip}[2]{\langle #1,#2\rangle}
\newcommand{\nm}[1]{\lVert #1\rVert}
\newcommand{\hs}[1]{\nm{#1}_{\HS}}
\newcommand{\scal}{\mathrm{sc}}
\newcommand{\fs}{f_{\scal}}
\newcommand{\bs}{B_{\scal}}
\newcommand{\eps}{\varepsilon}
\newcommand{\ii}{i_\circ}
\newcommand{\EE}{\mathsf E}
\newcommand{\CC}{\mathsf C}
\newcommand{\AAmp}{\mathsf A}
\newcommand{\RR}{\mathcal R}
\newcommand{\W}{\widehat}
\newcommand{\wt}{\widetilde}
\newcommand{\emp}{\mathrm{emp}}
\newcommand{\Sig}{\Sigma_*}
\newcommand{\Del}{\Delta_0}
\newcommand{\F}{\mathcal F}
\newcommand{\email}[1]{\href{mailto:#1}{\texttt{#1}}}
\newcommand{\topic}[1]{\par\smallskip\noindent\textbf{#1.}\enspace\ignorespaces}
\title{\vspace{-1.45em}\Large\bfseries Distribution-free learning by ordinary SGD can require\\[3pt]
superpolynomial dimension in fixed features}
\author{Zhengbin Chen\thanks{Shanghai University of Finance and Economics. \email{zbchen2005@gmail.com}}
\qquad Yunsen Liang\thanks{Gaoling School of Artificial Intelligence, Renmin University of China. \email{miraclysyunsenl@gmail.com}}
\qquad Xinyu Wang\thanks{Shenzhen International Graduate School, Tsinghua University. \email{xy-w26@mails.tsinghua.edu.cn}}}
\date{}
\begin{document}
\setlength{\abovedisplayskip}{8pt plus 2pt minus 3pt}
\setlength{\belowdisplayskip}{8pt plus 2pt minus 3pt}
\maketitle
\vspace{-1.55em}
\begin{abstract}
We construct a sequence of Boolean hypothesis classes that are learnable under every input distribution by fully connected, bias-free ReLU networks with independent Gaussian initialization, using single-example logistic SGD. All weights are updated simultaneously at one fixed learning rate, with architecture and hyperparameters independent of the target and the input distribution. Taking the sign of the average network score over the second half of training yields expected classification error tending to zero uniformly over targets and distributions. For these classes, exact dimension complexity---the minimum dimension of a shared feature map in which every target is represented exactly by a linear classifier---exceeds every fixed polynomial in $ST$, where $S$ is the parameter count and $T$ is the number of SGD updates. The learner uses a quasipolynomial parameter--step budget in the input dimension, and the separation already holds at fixed constant learning error. We resolve in the negative the ordinary-SGD formulation of the COLT 2026 open problem of Feldman, Kamath, and Srebro.
\end{abstract}

\section{Introduction}\label{sec:intro}
Training a neural network allows its hidden representation to adapt to the labeled sample. A basic theoretical question is how the resources needed to learn in this way compare with the dimension needed to represent an entire hypothesis class using a common fixed feature map. We study this question in distribution-free learning, where the same training prescription must succeed for every target and every input distribution.

The neural tangent kernel and lazy-training analyses describe regimes in which training is governed by a fixed linearization~\paperref{ntk,lazy}. Complementary work demonstrates limitations of random features and benefits of learned representations in regression, parity learning, sparse-function learning, and learning low-dimensional structure in high-dimensional data~\paperref{ys,resnet,parity,ghorbani,staircase,damian}. These developments motivate a quantitative comparison between the resources used to learn an adaptive representation and the size of a common fixed representation.

Dimension complexity provides a classical measure of the latter resource~\paperref{ben,alon}. For a Boolean class $H$ on $\mathcal X$, $\operatorname{dc}(H)$ is the smallest $d$ for which there exists a single map $\phi:\mathcal X\to\mathbb R^d$ such that every $h\in H$ is represented exactly on all of $\mathcal X$ by a linear classifier over $\phi$. The feature map is shared by all targets, and there are no computational or norm restrictions on the representation.

Feldman, Kamath, and Srebro~\paperref{fks} posed this comparison as an invited open problem at COLT 2026. Its SGD formulation asks whether distribution-free learning by Gaussian-initialized, fully connected ReLU networks trained with logistic SGD forces low dimension complexity in terms of network size and training duration. Recent work has established separations for distribution-independent SQ learning~\paperref{patel,mbsq} and for a two-stage neural-network training procedure~\paperref{barzilai}.

\newpage
\subsection{Our results}\label{sec:results}
We resolve the ordinary-SGD formulation of this open problem in the negative. We construct Boolean classes learned under every input distribution by fully connected, bias-free ReLU networks with independent Gaussian initialization, using single-example logistic SGD. All weights are updated simultaneously at one fixed learning rate, and prediction is the sign of the average score over the second half of training. The architecture and hyperparameters are independent of the target and the input distribution, and the expected classification error tends to zero uniformly over both. The networks have growing depth and use a quasipolynomial parameter--step budget in the ambient input dimension, with training analyzed in exact-real arithmetic. For these classes, even at a fixed constant classification error, exact dimension complexity grows faster than every fixed polynomial in $ST$, where $S$ is the number of trainable parameters and $T$ is the number of SGD updates.

\begin{theorem}[Distribution-free separation]\label{thm:main}
For every sufficiently large $n$, let $N=\lfloor n^{1/120}\rfloor$. There exist a nonempty class $\HH$ of total Boolean functions on $\X=\{-1,1\}^n$ and a network of depth $O(\log n)$ with $S$ parameters, a learning rate $\eta>0$, and a step count $T$, all chosen independently of $h$ and $\mu$, such that the predictor $A_T$ of Definition~\ref{def:sgd} satisfies
\begin{align}
 \sup_{h\in\HH,\,\mu\in\mathcal P(\X)}
 \E\Pr_{X\sim\mu}\{A_T(X)\ne h(X)\}
 &\le C(\log N)^{-1/2},\label{eq:risk}\\
 \dc(\HH)&\ge N^{N^3},\qquad \log(ST)=\Theta(\log^2 N).\label{eq:gap}
\end{align}
The expectation is over initialization and the training sequence. The test point is independent.
\end{theorem}

In particular, fix any $\eps_0\in(0,1/2)$, say $1/8$. The same sequence of learners attains error at most $\eps_0$ for all sufficiently large $n$, while for every fixed $d>0$,
\[
 \log\frac{\dc(\HH)}{(ST)^d}
 \ \ge\ N^3\log N-O_d(\log^2 N)\ \longrightarrow\ +\infty.
\]
Consequently no polynomial bound holds even if its exponent and prefactor are allowed to depend on $\eps_0$. The lower bound applies to exact common representations. It does not imply the same lower bound for approximate representations.

\topic{Proof overview}
Section~\ref{sec:class} constructs the class. Each positive example has an index, and each index admits a quadratic test that rejects every negative. The inner product with one positive example reveals information about the index of another, with only polynomially many exceptions.

Section~\ref{sec:geometry} analyzes the first example and the first example of the opposite label. Logistic saturation makes intervening updates negligible. Repeated layers shrink distances within an index faster than they shrink the signal separating indices. This lets us localize each quadratic test and correct the exceptions separately. The resulting separator is used only in the proof.

Section~\ref{sec:training} shows that one row of the last hidden layer stays active and records progress toward this separator. An energy bound controls the movement of the weights. A truncated-loss argument bounds the risk of the averaged predictor, including when only one label occurs.

\newpage
\subsection{Related Work}
\noindent\textbf{Dimension complexity and its relaxations.} Small VC dimension need not imply a low-dimensional exact common representation~\paperref{ben,alon}, and Razborov and Sherstov~\paperref{rs} establish exponential representation lower bounds for polynomial-size DNFs. Approximation and randomness can substantially reduce the required dimension~\paperref{kms,cmw}; the key separation examples in the latter work use partial concept classes. These distinctions are relevant here: our result concerns exact representations of total Boolean classes, and this complexity measure alone does not characterize the difficulty of approximate fixed-feature learning.

\smallskip\noindent\textbf{Neural networks and fixed features.} NTK and lazy-training analyses identify regimes governed by a fixed linearization~\paperref{ntk,lazy}. Complementary work studies random-feature limitations~\paperref{ys}, regularization~\paperref{wei}, covariate geometry~\paperref{ghorbani}, and learning parities, sparse functions, or low-dimensional polynomial structure~\paperref{parity,staircase,damian}. Allen-Zhu and Li~\paperref{resnet} already establish a distribution-free advantage of SGD-trained residual networks over arbitrary fixed features for squared-loss regression, with accuracy-dependent guarantees. Their learning objective and resource comparison differ from the fixed-error Boolean classification and exact dimension complexity studied here. The connections between gradient learnability, weak approximation, and tangent-kernel correlation are further developed by Malach, Yehudai, Shalev-Shwartz, and Shamir~\paperref{myss} and Malach, Kamath, Abbe, and Srebro~\paperref{mka}, under their respective assumptions, including fixed-distribution formulations. These works distinguish approximation or weak correlation from successful learning by a specified training process.

\smallskip\noindent\textbf{Statistical queries and gradient-based learning.} The SQ model~\paperref{kearns} and its general complexity characterizations~\paperref{feldman} provide a framework for studying algorithms based on approximate expectations, including first-order methods for stochastic convex optimization~\paperref{fgvs}. Universality and PAC/SQ comparisons show that network construction, initialization, batch size, and precision affect the power of gradient-based learning~\paperref{abbe20,abbe21}. Sherstov~\paperref{sher} already separated classical SQ dimension from exact dimension complexity; the known-marginal setting differs from a uniform learner handling an unknown distribution through standard SQ access. Patel~\paperref{patel} establishes the latter separation by combining DNF representation lower bounds~\paperref{rs} with advances in agnostic conjunction learning~\paperref{dkr,chen}. Mausberg~\paperref{mbsq} gives another separation, covering stronger representation variants and building on incidence constructions of Hatami et al.~\paperref{hatami}. Its unconditional runtime guarantee is polynomial in the explicit table size, while the separation is measured in query resources.

\smallskip\noindent\textbf{The prescribed SGD process and alternative formulations.} Feldman, Kamath, and Srebro~\paperref{fks} ask whether distribution-free learning under a prescribed neural-network training process forces low dimension complexity. Barzilai~\paperref{barzilai} obtains a separation through a single noisy signSGD hidden-layer update followed by projected output-layer SGD; its network is shallow, whereas our all-layer logistic-SGD construction has growing depth. Mausberg~\paperref{mbtime} gives complementary kernel-correlation restrictions for two-layer logistic SGD under bounded effective training time and additional width and sample conditions. Karchmer and Malach~\paperref{km} study average probabilistic dimension, target priors, and mini-batch methods with clipping and rounding conventions, which differ from exact common representation and exact-real single-example SGD. The counterexamples of Mausberg~\paperref{mbsq} concern the classical-SQ-dimension bound on average probabilistic dimension used in that proposed reduction; they do not by themselves settle the separate rounded-SGD claim.

\newpage
\section{Preliminaries}\label{sec:pre}
\subsection{Representation and learning}
Write $[s]_+=\max(s,0)$ and take $\sgn(s)=1$ for $s\ge0$ and $-1$ otherwise. The symbol $\log$ denotes the natural logarithm. On $\R^d$ we use the empirical inner product $\ip{x}{z}=x^\top z/d$ and norm $|x|=\sqrt{\ip{x}{x}}$, so cube points have unit norm. We use the usual Euclidean norm only when indicated by a subscript $2$ or $\mathrm F$.

\begin{definition}[Dimension complexity and sign rank]\label{def:dc}
For a nonempty class $\mathcal H\subseteq\{-1,1\}^{\mathcal X}$ on a finite domain, $\dc(\mathcal H)$ is the least $d\ge0$ for which a single map $\phi:\mathcal X\to\R^d$ and vectors $w_h\in\R^d$ satisfy
$h(x)=\sgn(w_h^\top\phi(x))$ for all $h,x$. A zero-dimensional score is zero. For a real matrix $D$ with no zero entries, $\sr(D)$ is the least rank of a matrix $C$ with $C_{ij}D_{ij}>0$ everywhere.
\end{definition}

\begin{lemma}[From a weighted table to dimension]\label{lem:forster}
Suppose a restriction of the evaluation table of $\mathcal H$ has the signs of a real $r\times s$ matrix $D$ with $|D_{ij}|\ge1$. View $D$ as the map $g\mapsto Dg/s$ between the uniform probability spaces on columns and rows. Then
$\dc(\mathcal H)\ge \sr(D)-1\ge \nm{D}_{\mathrm{unif}}^{-1}-1$.
\end{lemma}
\begin{proof}
A dimension-$d$ representation gives a score table of rank at most $d$. Add a small positive constant to each row, chosen small enough to preserve all its negative scores. This makes the signs strict at a cost of at most one in rank. The weighted Forster inequality (Theorem~3 of~\paperref{forster}), also stated as Eq.~(5.1) in~\paperref{rs}, gives $\sr(D)\ge\sqrt{rs}\min_{ij}|D_{ij}|/\nm{D}_{\mathrm{op},2}$. Rescaling the two norms and the averaging operator gives the result.
\end{proof}

\begin{definition}[Ordinary logistic SGD]\label{def:sgd}
For widths $n_0=n,\ldots,n_L=1$, let $f_\vartheta$ compose $L$ linear maps, with a coordinatewise ReLU between successive maps. The $S=\sum_{i=1}^L n_{i-1}n_i$ parameters are independent at initialization, with law $\mathcal N(0,1/n_{i-1})$ in layer $i$. Given $h\in\HH$ and an input distribution $\mu\in\mathcal P(\X)$, draw $X_0,\ldots,X_{T-1}$ independently from $\mu$, independently of initialization, and put $Y_t=h(X_t)$. For $\ell(y,f)=\log(1+e^{-yf})$ and $0\le t<T$, take
\begin{equation}\label{eq:sgd}
 \vartheta_{t+1}=\vartheta_t+\eta\lambda_t\nabla_\vartheta f_{\vartheta_t}(X_t),
 \qquad \lambda_t=\frac{Y_t}{1+\exp(Y_tf_{\vartheta_t}(X_t))}.
\end{equation}
The derivative used at a ReLU is $\one_{\{s>0\}}$, also at zero. All parameters are updated simultaneously in exact arithmetic at the same finite rate $\eta>0$. Return
\begin{equation}\label{eq:tail}
 A_T(X)=\sgn\left(\frac1{|I_T|}\sum_{t\in I_T} f_{\vartheta_t}(X)\right),
 \qquad I_T=\{\lceil T/2\rceil,\ldots,T\}.
\end{equation}
\end{definition}

\subsection{Normalized coordinates and the reference state}\label{sec:norm}
For a map $H$ from width $d$ to width $d'$ put $w=d'/d$. The adjoint and the Hilbert--Schmidt norm in the empirical metrics are $H^*=H^\top/w$ and $\hs{H}^2=\nm{H}_{\mathrm F}^2/w$. Write $\nm{H}$ for its operator norm and $vx^*$ for $z\mapsto v\ip{x}{z}$. Then $\hs{vx^*}=|v||x|$. We retain the original divisor when restricting to a subset of coordinates, extending by zero.

Our first $J$ hidden layers have matrices $H_i$, widths $m_i$ and ratios $w_i=m_i/m_{i-1}$ with $m_0=n$, $m_J=m$. The final hidden layer $H_*$ has width $q$, followed by output weights $a_{\rm out}$. Define
\begin{align*}
 V_0&=X,\qquad V_i=\sqrt2[H_i V_{i-1}]_+,\qquad \tau=2^{-J/2},\qquad \gamma=\eta^2\tau^2m,\\
 \bs&=\sqrt{\gamma m/q},\qquad \fs=\tau\sqrt{\gamma m},\qquad
 B=H_*/\bs,\qquad u=\sqrt q\,a_{\rm out}.
\end{align*}
The actual input to $H_*$ is $\tau V_J$. Write $V_J=R_X x_X$ with $R_X=|V_J|$ and $|x_X|=1$ whenever $R_X>0$. The actual score is $f=\fs\F(V_J)$, where $\F(V)=\ip{u}{[BV]_+}$.

\begin{lemma}[Exact update in normalized coordinates]\label{lem:update}
Let $I=\one_{\{BV_J>0\}}$ act diagonally and $\lambda=y/(1+e^{yf})$. In Hilbert--Schmidt gradients the update \eqref{eq:sgd} is
\begin{equation}\label{eq:normalized}
 \Delta u=\gamma\lambda[BV_J]_+,\quad
 \Delta B=\lambda(Iu)V_J^*,\quad
 \Delta H_i=\frac{\gamma\lambda}{w_i}\nabla_{H_i}\F(V_J).
\end{equation}
\end{lemma}
\begin{proof}
The factor $\eta\fs$ equals $\gamma$. In $H_i$ coordinates, the ordinary Euclidean gradient is the empirical Hilbert--Schmidt gradient divided by $w_i$. For $B$ the corresponding conversion, including the rescaling, is $(m/q)/\bs^2=1/\gamma$. For $u$ the two factors $\sqrt q$ cancel the divisor $q$.
\end{proof}

\begin{definition}[Pilots and reference state]\label{def:pilots}
Let $a=X_0$. The \emph{switch} is the first update on an example $b$ with $h(b)\ne h(a)$, when it exists. We call $a,b$ the pilots. For the analysis, orient the labels by $y_X=h(a)h(X)$ and multiply the initial output by $h(a)$. A prime denotes the state after the first update. A hat denotes the \emph{reference state} obtained from that state by just one more update on $b$ with gain $-1$.
\end{definition}
By \eqref{eq:normalized}, orientation preserves the hidden trajectory and all signed scores. The initialization law is unchanged conditional on the samples. We use the original labels in \eqref{eq:tail}, in particular for ties. No reference update is performed by the learner.

\subsection{Gaussian kernels and moments}\label{sec:kernels}
For standard normal variables $Z_a,Z_b$ with correlation $c$, put
\begin{equation}\label{eq:kernel}
\begin{aligned}
 p_0(c)&=2\Pr(Z_a,Z_b>0)=1-\arccos(c)/\pi,\\
 \psi(c)&=2\E[Z_a]_+[Z_b]_+=cp_0(c)+\sqrt{1-c^2}/\pi,\\
 M_2(c)&=2\E\one_{\{Z_a>0\}}[Z_b]_+^2=p_0(c)+c\sqrt{1-c^2}/\pi.
\end{aligned}
\end{equation}
Write $\psi_i$ for the $i$-fold iterate, $\psi_0(c)=c$. In particular $\psi'=p_0$, $\psi(c)\ge c$, and $M_2'(c)=2\sqrt{1-c^2}/\pi$. We also need one perturbed moment. For an independent standard normal $E$ let
\[
 A=\sqrt2[Z_a]_+,\qquad V=\sqrt2[Z_b+\eps c\one_{\{Z_a>0\}}E]_+ .
\]
Define
\[
 S_\eps(c)=\E AV,\quad D_\eps(c)^2=\E V^2,\quad
 F_\eps(c)=D_\eps(c)\psi\big(S_\eps(c)/D_\eps(c)\big).
\]
Appendix~\ref{app:gauss} derives these formulas and collects the uniform estimates used below.

\section{A class with large dimension and indexed positives}\label{sec:class}
We encode the indices of positive examples in inner products while keeping $\dc(\HH)$ large. Set
\[
 \rho=N^{-1},\qquad J_0=64N^3,\qquad
 u_j=\tfrac12(1+j/(J_0N)),\qquad 0\le j\le J_0.
\]
\begin{proposition}[Class construction]\label{prop:class}
There is a class $\HH$ on $\X$ with $\dc(\HH)\ge N^{N^3}$ such that each $h\in\HH$ admits an index $j(X)$ on its positive inputs, a vector $v_h$ with $|v_h|\le\rho$, and quadratic tests $p_j^*$ of absolute coefficient sum $N^{O(1)}$ satisfying the following properties.
\begin{itemize}
\item Every positive satisfies $\ip{v_h}{X}\ge\rho^2/16$. For each unit vector $e$, outside a set of $N^{O(1)}$ positives depending on $e$,
\begin{equation}\label{eq:line}
 \ip{e}{X}=\ip{e}{v_h}u_{j(X)}+O(N^{-8}).
\end{equation}
\item On positives, $p_{j(X)}^*(X)\ge4$. On negatives, $p_j^*(X)\le-4$ for every $j$.
\end{itemize}
\end{proposition}
The construction uses a signed combination of product distributions. Its Fourier coefficients are small by interpolation. We then restrict the columns so the positive examples have almost orthogonal residuals. This restriction must preserve the spectral bound needed for sign rank.

\subsection{Two votes and a signed interpolation}
A row and a column each have two blocks of $d=N^{100}$ signs. Multiply them coordinatewise, and write $v,w$ for the two resulting block means divided by $\rho$. Let $L_0=d\rho^2=N^{98}$, $\chi=N^{-32}$ and
\[
 I(t)=\tfrac12\big((1+t)\log(1+t)+(1-t)\log(1-t)\big),\quad
 R(t)=2I(\rho t)/\rho^2 .
\]
The equation $R(v)+R(W(v))=1$ determines a smooth $W$ near $(1/2,\sqrt3/2)$ with uniformly bounded derivatives of each fixed order, since $R(t)$ extends to $t^2$ at $\rho=0$. Let $A(v)$ be $v$ times the degree-31 Taylor polynomial of $W(v)/v$ at $1/2$. Then $A(0)=0$, its coefficients are bounded, and for $W_j=A(u_j)$,
\[
 R(u_j)+R(W_j)=1+O(\chi),\qquad W_j\in[1/2,1].
\]
Thus each center has the same large-deviation cost up to $O(L_0\chi)$.

Set $p_j=b_0-\chi^{-2}((v-u_j)^2+(w-W_j)^2)$ and let $h_{\rm tab}=1$ if some even $j$ has $p_j>0$, and $-1$ otherwise. Choose $b_0$ at the midpoint of a longest interval left in $[1,2]$ by all zeros in $b_0$ for possible counts and indices. There are at most $(d+1)^2(J_0+1)$ cuts. The half-length $\delta_0$ is at least $N^{-C}$, and $|p_j|\ge\delta_0$ everywhere. The regions $\{p_j>0\}$ are disjoint because $|v-u_j|\le2\chi$ there.

Let $U$ denote uniform measure on masked signs. Let $f_j$ be the density relative to $U$ of independent signs with means $\rho u_j,\rho W_j$ in the two blocks. The Lagrange weights for evaluating at zero give the table
\begin{equation}\label{eq:mix}
 a_j=\prod_{i\ne j}\frac{u_i}{u_i-u_j},\qquad
 F=-1+\sum_{j=0}^{J_0}a_jf_j\one_{\{p_j>0\}} .
\end{equation}
\begin{lemma}[Fourier bounds]\label{lem:fourier}
Put $\nu=(2N)^{-N^3}$ and $k=\chi^{-1}$. For some absolute $C$,
\begin{align*}
 Fh_{\rm tab}&\ge1,\qquad
 \E_U F^2\le R_*:=\exp(L_0/2+CL_0\chi),\qquad
 U(h_{\rm tab}=1)\le\exp(-L_0/2+CL_0\chi),\\
 |\W F_\theta|&\le\nu\quad\text{for all characters},\qquad
 |\W F_\theta|\le e^{-k}\quad\text{if }|\theta|>k.
\end{align*}
\end{lemma}
\begin{proof}
Grid spacing gives $\sgn(a_j)=(-1)^j$, $|a_j|\ge1$, and $\sum_j|a_j|\le\exp(O(N^3\log N))$. A sign $x$ of mean $t$ contributes $\log(1+tx)$ to the log density. Thus $\log f_j$ is affine in the votes, with slopes $d\rho\operatorname{arctanh}(\rho u_j)$ and $d\rho\operatorname{arctanh}(\rho W_j)$, both $O(L_0)$. At the center its value is $d(I(\rho u_j)+I(\rho W_j))$. On its region, $f_j=\exp(L_0/2+O(L_0\chi))>2$. This proves the sign and mass claims by disjointness and integration. For the second moment use $\nm F_\infty\E_U|F|$ and $\E_U|F|\le1+\sum_j|a_j|$.

First omit the indicators in \eqref{eq:mix}. A character with $\ell,r$ coordinates from the two blocks has expectation $\rho^s B(u_j)$ under $f_j$, where $s=\ell+r$ and $B(x)=x^\ell A(x)^r$. For $s\le2N^3$, $\deg B\le32s\le J_0$. Interpolation reproduces $B(0)$, which gives precisely the coefficient canceled by the constant $-1$. For larger $s$, put $t=J_0+1$. The remainder formula gives
\[
 \left|\sum_j a_jB(u_j)\right|
 \le \max_{x\in[0,1]}|B^{(t)}(x)|/t!\le C^s.
\]
Indeed $B(0)=0$, the product of the nodes is at most one, the absolute coefficient sum is at most $C_1^s$, and normalized differentiation multiplies each coefficient by at most $2^{32s}$. The error is bounded by $(C/N)^s=o(\nu)$, also $o(e^{-k})$ when $s>k$. Restoring the indicators costs at most $O(e^{-cL_0\chi^2})\sum_j|a_j|$ by concentration of the two independent block means. Here $L_0\chi^2=N^{34}$.
\end{proof}

\subsection{Restricting the table and selecting good rows}\label{sec:restriction}
Identify bits $x$ with signs $(-1)^x$ and let $A$ now be a uniform matrix over $\mathbb F_2$ of size $2d\times a_0$, where
\[
 a_0=\left\lceil(L_0/2+L_0N\chi)/\log 2\right\rceil,\qquad M_*=2^{a_0}.
\]
Use addresses $z\in\mathbb F_2^{a_0}$ as columns and $y\in\mathbb F_2^{2d}$ as rows. As in Fourier-based spectral bounds for sign matrices~\paperref{pattern}, one can compute the operator norm by grouping characters. Here the groups are fibers of $A^\top$.

\begin{lemma}[Column restriction]\label{lem:columns}
One can fix $A$ so the table $F(y+Az)$ has uniform operator norm at most $\sqrt2\,\nu$ and at least half the rows have the following property. In sign notation let $y_1,X_1$ be the main blocks of $y,Az$ and put $r_z=X_1-\rho v y_1$. For distinct positive addresses in the row,
$|\ip{r_z}{r_{z'}}|\le s^2$, where $s=N^{-8}$.
\end{lemma}
\begin{proof}
Averaging against the address character $e_\alpha$ gives $\sum_{A^\top\theta=\alpha}\W F_\theta e_\theta(y)$. These images are orthogonal, so the squared norm is the maximum Fourier mass of a fiber. Low-degree characters $|\theta|\le k$ have distinct images except with probability at most $(2d+1)^{2k}/M_*=o(1)$.

For the others the weights $\W F_\theta^2$ are at most $e^{-2k}$ and sum to at most $R_*$ by Parseval. If their mass in one fiber exceeds $\nu^2$, then the sum of products of weights over ordered linearly independent $k$-tuples there is at least $(\nu^2/2)^k$. At each choice the preceding span removes mass at most $2^k e^{-2k}$. The images of an independent tuple are independent and uniform. Markov's inequality and a union bound over the fibers give failure probability at most
\[
 M_*\left(\frac{2R_*}{M_*\nu^2}\right)^k=o(1),
\]
since $\log(M_*/R_*)\ge L_0N\chi/2$ eventually. This proves the norm bound.

For a uniform independent row and $z\ne z'$, $y+Az$ and $y+Az'$ are independent uniform vectors. Their difference is uniform independently of the first. Multiplying both residuals by $y_1$ preserves their pairing and centers the two masked blocks. Conditional on the counts they are independent uniform slices. Fix the first slice vector. Generate the second with independent signs of the required mean and condition on its count, a binomial mode of probability at least $1/(d+1)$. The bounded-sum inequality gives conditional failure probability at most $2(d+1)e^{-cds^4}$. The expected fraction of rows with any violating positive pair is at most
\[
 2(d+1)M_*^2 U(h_{\rm tab}=1)^2 e^{-cds^4}=o(1),
\]
since $ds^4=N^{68}$ whereas $L_0N\chi=N^{67}$. Markov's inequality gives the simultaneous choice.
\end{proof}

Call a row good if it satisfies the residual bound in Lemma~\ref{lem:columns}. Retain only the good rows. Since they comprise at least half of the table, the uniform operator norm increases by a factor of at most $\sqrt2$ and is therefore at most $2\nu$. By Lemmas~\ref{lem:forster} and~\ref{lem:fourier}, any class realizing their signs on the encoded addresses has dimension complexity at least $(2\nu)^{-1}-1\ge N^{N^3}$.

\subsection{Encoding the cube and consequences for the pilots}\label{sec:encoding}
\begin{proof}[Proof of Proposition~\ref{prop:class}]
We encode each column as a distinct point of $\X$ and extend every good row to a target on the entire cube. The preceding bound then applies to the restriction to valid words.

Each word stores $z$ and the bits $c_{ih}$ of the integer sums $\sum_j A_{ij}z_j$ in $b=\lceil\log_2(a_0+1)\rceil$ positions. Their low bits give $Az$. Fill the remaining positions with equal numbers of copies of the $d$ main low bits and fewer than $d$ zero bits. In bit coordinates $(1-X_i)/2$ put
\[
 V_{\rm code}=\sum_i\left(\sum_j A_{ij}z_j-\sum_{h=0}^{b-1}2^hc_{ih}\right)^2
       +\text{the sum of squared copy and padding errors}.
\]
There is one word of value zero per address. All others have value at least one and receive label $-1$ for every target. Valid words receive the table labels. The polynomial has absolute coefficient sum $O(n+da_0^2)$. Since the votes are linear in low-bit signs, the even tests $p_j^*=4(p_j-3V_{\rm code})/\delta_0$ and odd tests $p_j^*=-4$ are quadratic with the asserted bounds. Indeed $p_j\le2$ even on invalid words. Each positive has a unique even index.

Let the repeated main coordinates occupy fraction $s_0$. All other coordinates together number $O(N^{100}\log N)$, a fraction at most $N^{-18}$. Take $v_h$ equal to $\rho$ times the repeated main mask, zero elsewhere. Then $|v_h|\le\rho$ and $\ip{v_h}{X}=s_0\rho^2 v\ge\rho^2/16$ on positives. A unit functional restricted to the repeated block pulls back to a functional of norm at most one. The other coordinates contribute at most $N^{-9}$. For $t$ residuals having pairing larger than $2s$ in absolute value with this functional, sign them to align the pairings. Their sum has squared norm at least $4t^2s^2$ and at most $t+t^2s^2$ because $|r_z|\le1$. Thus $t\le s^{-2}$. Using $|v-u_{j(X)}|\le2\chi$ gives \eqref{eq:line}.
\end{proof}

\begin{definition}[Regular positives]\label{def:regular}
Fix opposite pilots in either order. Write $z_{ab}=\ip a b$, $x_i=\ip i X$ and $s_i=\ip i{v_h}$ for $i=a,b$. Call a positive $X$ regular if it is neither pilot and belongs to neither exceptional set of \eqref{eq:line} for $e=a,b$.
\end{definition}
There are at most $N^{O(1)}$ other positives. One pilot is positive, so
\begin{equation}\label{eq:pair}
 x_i=s_i u_{j(X)}+O(N^{-8})\quad\text{on regular positives},\qquad
 \rho^2/16\le\max(|s_a|,|s_b|)\le\rho .
\end{equation}
The negative pilot can be arbitrary, even the antipode of the positive one. The rest of the proof uses the construction only through the properties in Proposition~\ref{prop:class} and their consequence \eqref{eq:pair} for the pilots.

\section{How two updates create a separator}\label{sec:geometry}
Choose a sufficiently large fixed integer $p$. Set $q=\lceil\log_2 N\rceil$, $P=2^{pq}$, $\Sig=P^{2/5}$ and $\Del=P^{-1/4}$. In the remainder, high probability means failure probability $O(q^{-1/2})$ for a prescribed target and prescribed pilots, uniformly in those choices. All claims about queries hold simultaneously on the cube. The pilots will be fixed by conditioning on the sample sequence.

\begin{proposition}[Geometry at the switch]\label{prop:geometry}
There is a choice of widths, rate and duration with $J=O(\log N)$, $1\le w_i\le2P^{40}$, $\gamma\asymp P$, $T=m$ and $\log m=\Theta(\log^2 N)$ with the following properties.
\begin{enumerate}
\item For fixed $a$, with high probability every nonempty prefix of length at most $T$ starting at $a$ with the same label has all oriented scores in $[c\fs,C\fs]$. For fixed opposite pilots $a,b$, with high probability the state immediately after the switch differs from the reference by at most $m^{-4}$ in each of $H_i,B,u$ in Hilbert--Schmidt or vector norm.
\item For this pair, with high probability there is a vector $v$ such that
\begin{equation}\label{eq:margin}
 \sqrt q\,|v|\le\Sig/N,\qquad
 y_X\ip v{\W x_X}\ge1\quad(X\in\X).
\end{equation}
Moreover $P^{-8}\le\W R_X\le P^{-7}$ and the reference directions have diameter $O(\Del)$.
\end{enumerate}
\end{proposition}
Repeated layers shrink distances within each index faster than they attenuate the signal between indices. This gap lets us localize the quadratic tests and correct the exceptions.

\subsection{Architecture and parameter choices}\label{sec:arch}
Set
\[
 M=p^3q,\quad h_0=1/M,\quad K=16q,\quad
 \gamma=8P/F_{1/2}(1),\quad \eta=\sqrt{\gamma/m}/\tau,\quad T=m.
\]
The first $J=M+2+K(p+1)+2$ hidden layers, in order, are
\[
 \underbrace{\text{prefix}}_{M\text{ layers}}\quad
 \EE\,\AAmp\quad(\CC^p\AAmp)^K\quad\text{tilt}\quad\text{expansion}.
\]
The prefix makes pilot directions close. The entry layer $\EE$ initializes two scalar coordinates. Each $\CC$ reduces distances and each $\AAmp$ amplifies the relative difference of one coordinate. The tilt converts that difference into angular separation. The expansion provides the features for combining the quadratic tests. These names describe only the widths of ordinary dense ReLU layers.

Use width ratio $P^{40}$ throughout the prefix. From entry onward let $w_i=\mu_i P^{a_i}$, where $\mu_{M+1}=1$. We specify the remaining constant multipliers after \eqref{eq:maps} below, with $w_J=\gamma/w_{J-1}^2$ before rounding. Write $\ii=J-2$ for the last $\AAmp$. All exponents are exact. Set $a'=a_{i+1}$ and $a_J=.98$.
\begin{equation}\label{eq:powers}
\begin{array}{lccccc}
\toprule
 i & a_i & b_i & c_i & j_i & 2c_i-3j_i\\
\midrule
 \EE & .5725&0&.4275&.285&0\\
 \AAmp & .57&.4275&.0025&.0025&-.0025\\
 \text{first }\CC\text{ in a block}&.995-3a'/4&.005&3a'/4&a'/2&0\\
 \text{other }\CC &(4-3a')/7&3a_i/4&3a'/4&a'/2&0\\
 \text{tilt}&.01&.005&.985&.49&.5\\
\bottomrule
\end{array}
\end{equation}
Read each chain of $\CC$ layers backwards. At distance $k$ from the next $\AAmp$, a noninitial $\CC$ has $a_i=.4+.17(-3/7)^k$, so $a_i>.32$ from entry through $\ii$. The identities
\[
 a_i+b_i+c_i=1,\qquad j_i=\min(c_i,a'/2),\qquad
 b_{i+1}=3j_i-c_i\quad(i\le\ii)
\]
explain the schedule from entry through tilt. A pairing of size $P^{-b_i}$ gives an update of size $P^{c_i}$, and the surviving rows contribute squared length of order $P^{2c_i-3j_i}$. We need this length to be of constant order on $\EE,\CC$, negligible on $\AAmp$, and large at the tilt.

Round each new width to the nearest integer after multiplication by the proposed ratio. In identities $\mu_i$ denotes the actual $w_i P^{-a_i}$, with relative rounding error $O(P^{-10})$. This gives the claimed resource bounds and $\tau\le2^{-M/2}\le P^{-10}$. We write $A\simeq B$ for additive error $O(P^{-c})$ in the indicated norm for some $c>0$ independent of $p$. Constants may depend on fixed $p$. Exponents $C$ in costs $N^C$ compared with $P$ are independent of $p$. Since $N^p\le P<(2N)^p$, a fixed number of roots, factors $N^C$, and sums over $O(\log N)$ layers preserve such an error for large enough $p$.

\subsection{The state after the two pilot updates}\label{sec:pilots}
In this section and the appendices $H_i$ denotes the initial matrix, and bars denote unit normalization. In the passes on $a$ at initialization and on $b$ after the first update, set
\[
 A_0=a,\quad B_0=b,\qquad A_i=\sqrt2[H_i A_{i-1}]_+,\quad
 \wt Z_i=H_i'B_{i-1},\quad B_i=\sqrt2[\wt Z_i]_+ .
\]
The subscript distinguishes the vector $B_i$ from the matrix $B$. Put $\wt Z_*=H_*' B_J$, $I_a=\one_{\{H_* A_J>0\}}$, $I_b=\one_{\{\wt Z_*>0\}}$ and, with $u^0$ the oriented initial output,
\[
 W_0=|I_a u^0|,\quad W_+=|I_a[u^0]_+|,\quad
 \eps=W_0/\sqrt2,\quad c=\psi_{\ii}(z_{ab}),\quad
 \Lambda=4W_+^2 F_\eps(c)/F_{1/2}(1).
\]
The old pilot angles are $\varphi_i=\arccos\psi_{i-1}(z_{ab})$. By Lemma~\ref{lem:angle}, for $2\le i\le J+1$,
\begin{equation}\label{eq:angles}
 \sin\varphi_i\asymp\varphi_i\asymp\min(i^{-1},\sqrt{1-z_{ab}})\ge N^{-C}.
\end{equation}

\begin{lemma}[Pilot estimates]\label{lem:pilot}
With high probability part 1 of Proposition~\ref{prop:geometry} holds, $\Lambda=1+o(1)$, and the reference matrices satisfy
\begin{align}
 \W H_i&=H_i'-(P\Lambda/w_i)D_i B_{i-1}^*,\label{eq:hat}\\
 \W B&=H_*/\bs+\lambda_0 D_*^0 A_J^*-D_*^1 B_J^*,\qquad
 \W u=u'-(\gamma/\bs)[\wt Z_*]_+ ,\label{eq:hatlast}
\end{align}
where $D_*^0=I_a u^0$, $D_*^1=I_b u'$ and $|D_i|\asymp1$. From entry through the tilt, on rows with $\wt Z_i>0$,
\begin{equation}\label{eq:adjrow}
 D_i=2Q_i\wt Z_i+2\beta_i |A_{i-1}|[Z_a]_+
          +\sqrt{2/w_{i+1}}\,|D_{i+1}|E ,
 \qquad Z_a=H_i\bar A_{i-1}.
\end{equation}
It vanishes on the other rows. Here $E$ is a unit combination of two Gaussian arrays as in Appendix~\ref{app:passes}. Both $Q_i$ and $\beta_i$ are bounded above and below by absolute positive constants. Through $\ii$, $|A_i|,|B_i|\simeq1$, $\ip{\bar A_i}{\bar B_i}\simeq\cos\varphi_{i+1}$, and for $M+1\le i\le\ii$,
\begin{align}
 \beta_i&\simeq\beta_i^\circ=\frac{F_\eps'(c)}{F_\eps(c)}
 \prod_{j=i+1}^{\ii}p_0(\cos\varphi_j),\qquad
 Q_i\simeq Q_i^\circ=1-\beta_i^\circ\cos\varphi_{i+1},\label{eq:coeff}\\
 |D_i|^2/2&\simeq d_i=1+(\beta_i^\circ)^2
 \big(M_2(\cos\varphi_i)-\cos^2\varphi_{i+1}\big)=1+O(h_0).\label{eq:adjnorm}
\end{align}
In particular $Q_i^\circ=Q^\circ+O(p^{-2})+o(1)$, where $Q^\circ=1-F_{1/2}'(1)/F_{1/2}(1)>0$.
\end{lemma}
Appendix~\ref{app:passes} proves this lemma by exposing the forward and backward passes in order. The crucial distinction in \eqref{eq:adjrow} is between a deterministic contribution in the plane of the two pilot activations and a smaller Gaussian contribution. The latter matters on rows where the deterministic part is close to zero.

\subsection{The block recursion and two contraction rates}\label{sec:blocks}
Let $U$ be the incoming unit query at layer $i$ in the reference state. From entry through tilt let $A_\perp$ be the normalized projection of $A_{i-1}$ off $B_{i-1}$. Use coordinates
\begin{equation}\label{eq:coords}
 t=\ip{\bar B_{i-1}}U,\quad z=\frac{\mu_i P^{-b_i}U}{\ip{B_{i-1}}U},
 \qquad \omega=|z|^2,\quad \xi=\ip{A_\perp}U .
\end{equation}
The pairing is positive by the induction below. Since $\ip{B_{i-1}}z=w_iP^{c_i-1}$, the second update in \eqref{eq:hat} now shifts every query by exactly the same vector. Put
\begin{equation}\label{eq:Y}
 Y=\sqrt2[H_i'z-\Lambda P^{c_i}D_i]_+,\quad
 r=|Y|/|z|,\quad g=P^{3j_i-c_i}\ip{B_i}Y,\quad U^+=Y/|Y|.
\end{equation}
By homogeneity $r$ is the length factor on a unit input, and $z^+=\mu_{i+1}Y/g$ through $\ii$.

In the prefix both changes have norm $O(P/w_i)$ by \eqref{eq:hat} and \eqref{eq:first} below. Applying Lemma~\ref{lem:uniform} to the original ReLU moments and using $|\psi'|\le1$ at each step gives length factors $1+O(P^{-8})$ and Gram entries $\psi_M(\ip X{X'})+O(P^{-8})$. This holds also across the initial, first and reference states. In particular, at entry
\begin{equation}\label{eq:entrypair}
 \ip{\bar A_M}U\simeq u=\psi_M(x_a),\qquad t\simeq v=\psi_M(x_b).
\end{equation}

For standard normal readings $Z_a,Z,L$ with pairwise correlations $\cos\varphi$ for $(Z_a,Z)$, $u=\cos\theta$ for $(Z_a,L)$ and $v=\cos\delta$ for $(Z,L)$, define
\[
 \RR_\varphi(u,v)=2\E\one_{\{Z<0\}}[Z_a]_+[L]_+,\qquad
 K_\varphi(\xi)=\RR_\varphi(\sin\varphi\,\xi,0)/\sin\varphi^+,
 \quad \varphi^+=\arccos\psi(\cos\varphi).
\]
We will use
\begin{equation}\label{eq:R}
 2\pi\RR_\varphi(u,v)=(\varphi+\delta-\theta)u+\sin\theta-\sin(\varphi+\delta)
 =\int_\theta^{\varphi+\delta}(\cos\theta-\cos s)\,ds.
\end{equation}
Indeed reflection expresses $\RR_\varphi-\psi(u)/2$ as the expectation on $Z<0$ of
$Z_a[L]_++L[Z_a]_+-Z_aL$. Apply \eqref{eq:ibp} with the gate $-Z>0$ and use symmetry in the final term. Thus $2\pi\partial_u\RR_\varphi=\varphi+\delta-\theta$. The interval has length at most $2\varphi$ by the angle triangle inequality, so $K_\varphi$ and its derivative are $O(\varphi)$ on $|\xi|\le1/3$.

\begin{lemma}[One layer]\label{lem:layer}
Suppose $\omega\asymp1$ and, after entry, $|\xi|\le1/3$. Let $\varphi=\varphi_i$, $H(s)=(1-s)^2(2+s)/(48\pi)$, and define
\[
 (\sigma,\xi_0)=
 \begin{cases}
 (|z|,\xi)&\text{on }\AAmp,\\
 (\Lambda\sqrt{2/\mu_{i+1}}\,|D_{i+1}|,0)&\text{otherwise}.
 \end{cases}
\]
Through the tilt, for $Y_+=\one_{\{\wt Z_i>0\}}Y$,
\begin{equation}\label{eq:stripmoments}
 g\simeq\frac{\sigma^3 H(\xi_0)}{(Q_i\Lambda)^2},\qquad
 P^{3j_i-2c_i}|Y_+|^2\simeq4Q_i\Lambda g .
\end{equation}
On $\CC,\AAmp$,
\begin{equation}\label{eq:recur}
 r^2\simeq\tfrac12+\one_{\{i\text{ is }\CC\}}4Q_i\Lambda g/\omega,\quad
 \omega^+=\mu_{i+1}^2\omega r^2/g^2,\quad
 \xi^+\simeq K_\varphi(\xi)/r .
\end{equation}
At entry use $\omega\simeq v^{-2}$, replace $1/2$ in the $\CC$ rule by $M_2(-v)$ and take $\xi^+\simeq\RR_\varphi(u,v)/(r\sin\varphi^+)$. On $\CC,\AAmp$ two queries satisfy
\begin{equation}\label{eq:contract}
 |Y-\wt Y|\le(1/\sqrt2+O(P^{-c'}))|z-\wt z|
\end{equation}
for some absolute $c'>0$.
\end{lemma}
The proof in Appendix~\ref{app:strip} evaluates a narrow strip of rows on which the second pilot was active. The other rows give the term $1/2$ and the contraction in \eqref{eq:contract}.

\topic{Fixing the widths}
Consider the comparison recursion that drops the errors, ignores rounding and uses $Q=Q_i^\circ$ and $2d_i$ for $Q_i$ and $|D_i|^2$. Conditional on the pilots, only $W_0,W_+$ remain random. Write $\nu=\mu_{i+1}$ locally. On $\EE,\CC$, putting $\mathfrak b_i=d_{i+1}^{3/2}/(3\pi)$ gives $g=\mathfrak b_i\Lambda/(Q^2\nu^{3/2})$. At entry put $\Lambda_e^2=4\mathfrak b_i\Lambda^2/(Q\nu^{3/2})$. Then
\begin{equation}\label{eq:entry}
\begin{aligned}
 m_e&=M_2(-v)/v^2,& k_e&=\RR_\varphi(u,v)/(v\sin\varphi^+),\\
 \omega_1&=\frac{4Q^3\nu^{7/2}}{\mathfrak b_i}(1+m_e/\Lambda_e^2),&
 \xi_1&=k_e/\sqrt{\Lambda_e^2+m_e}.
\end{aligned}
\end{equation}
Here $m_e=O(h_0^3)$ since $M_2(-\cos w)=O(w^3)$. Also $k_e=O(h_0\varphi)$ by \eqref{eq:R} since the cosine has slope $O(h_0)$ over an interval of length at most $2\varphi$. The remaining first-coordinate maps are
\begin{equation}\label{eq:maps}
 \CC:\ \omega^+=\frac{Q^4\nu^5}{2\mathfrak b_i^2\Lambda^2}\omega+
 \frac{4Q^3\nu^{7/2}}{\mathfrak b_i},\qquad
 \AAmp:\ \omega^+=\left(\frac{Q^2\Lambda^2\nu}{\sqrt2 H(\xi)\omega}\right)^2 .
\end{equation}
For the nominal maps take $\Lambda=1$, $Q=Q^\circ$, $\mathfrak b_i=1/(3\pi)$, $\xi=m_e=k_e=0$. After each $\CC$ choose $\nu$ for nominal slope $\kappa_0=.49^{1/p}$. The common fixed point $\Omega$ is the intercept divided by $1-\kappa_0$, hence $\Omega\asymp p$. Choose the multiplier after $\EE$ to send the nominal entry to $\Omega$ and after each $\AAmp$ to fix $\Omega$. The displayed powers give unique positive choices, of orders $p^{2/7}$ and $p^{3/2}$ respectively. Explicitly, with $b_\circ=1/(3\pi)$, the multipliers following $\CC,\EE,\AAmp$ are respectively
\[
 \nu_C=\left(\frac{2b_\circ^2\kappa_0}{(Q^\circ)^4}\right)^{1/5},\quad
 \nu_E=\left(\frac{\Omega b_\circ}{4(Q^\circ)^3}\right)^{2/7},\quad
 \nu_A=\frac{\sqrt2 H(0)\Omega^{3/2}}{(Q^\circ)^2},
 \quad \Omega=\frac{4(Q^\circ)^3\nu_C^{7/2}}{b_\circ(1-\kappa_0)} .
\]
These choices use no sample information.

\begin{lemma}[Two contraction rates]\label{lem:rates}
In the coordinate $x=\frac12\log(\omega/\Omega)$ a comparison block $\CC^p\AAmp$ maps a fixed small rectangle around $(0,0)$ strictly into itself. If $\kappa=\prod_{\CC}(2r^2)^{-1}$ over that block, then
\begin{equation}\label{eq:deriv}
 .487<\kappa<.493,\qquad
 D_{x,\xi}(x_{\rm out},\xi_{\rm out})=
 \begin{pmatrix}-2\kappa&0\\0&0\end{pmatrix}+O(h_0).
\end{equation}
For two queries let $\Delta_e$ be the maximum-norm difference of their comparison coordinates just after entry. Write $d_k$ for $|z-\wt z|/\sqrt{|z||\wt z|}$ after the first $\AAmp$ and $k$ blocks. Then
\begin{equation}\label{eq:rates}
 d_k\le C(2^{-k/2}d_0+.99^k\Delta_e)+O(P^{-c'}).
\end{equation}
\end{lemma}
\begin{proof}
A nominal chain of $p$ layers sends $e^{2x}$ to $.51+.49e^{2x}$. The following $\AAmp$ sends $x$ to $-2x$. Thus the nominal block sends $x$ to $-\log(.51+.49e^{2x})$ with derivative $-.98$ at zero. Each actual comparison slope and intercept on $\CC$ differs from nominal by relative $O(p^{-2})+o(1)$ by Lemma~\ref{lem:pilot}. All partial compositions differ by relative $O(1/p)+o(1)$ in their affine coefficients, which are sums of positive products of at most $p$ terms. Consequently $\omega/\Omega\in(1/2,2)$ throughout and the chain derivative in $x$ is
\[
 \kappa=\frac{.49e^{2x}}{.51+.49e^{2x}}+O(1/p)+o(1).
\]
The product formula for $\kappa$ follows from \eqref{eq:recur}. Each $\xi$ map and its derivatives are $O(h_0)$ by \eqref{eq:R}. At $\AAmp$ the first coordinate becomes $-2x-\log(H(\xi)/H(0))$ plus a constant $O(p^{-2})+o(1)$. Choosing the rectangle small, then $p$ and $N$ large, gives \eqref{eq:deriv}. The maximum-norm Lipschitz constant is at most $.99$ and the center displacement can be made arbitrarily small. The first $\EE\AAmp$ lands in the rectangle by \eqref{eq:entry}. This proves the induction hypotheses of Lemma~\ref{lem:layer}, including $g>0$. Bounded within-block derivatives and contraction between blocks keep all accumulated coordinate errors $O(P^{-c'})$, decreasing $c'$ if necessary.

For distances, use the identity
\[
 d(z,\wt z)^2=\frac{|z-\wt z|^2}{|z||\wt z|}
 =|U-\wt U|^2+4\sinh^2((x-\wt x)/2).
\]
Equation~\eqref{eq:contract} bounds $d(Y,\wt Y)^2$ by $d(z,\wt z)^2/(2r\wt r)$ up to $O(P^{-c'})$. On $\CC$ the same holds for $d(z^+,\wt z^+)$ squared, since $g$ is common up to this error. On $\AAmp$ it controls the squared unit distance and $2r\wt r\simeq1$. Hence
\[
 d_{\rm out}^2\le\sqrt{\kappa\wt\kappa}\,d_{\rm in}^2
       +4\sinh^2((x_{\rm out}-\wt x_{\rm out})/2)+O(P^{-c'}).
\]
The coefficient is below $1/2$, and the comparison difference after $k$ blocks is $O(.99^k\Delta_e)$. Summing the recurrence gives \eqref{eq:rates} since $1/2<.99^2$.
\end{proof}
The incoming unit diameters have bounded sum, also within blocks since $2r^2\ge1$ in the comparison chains and $p$ is fixed. A block has length factor $2^{-p/2}(2\kappa)^{-1/2}$ up to $O(P^{-c'})$. Since $2^{-Kp/2}=P^{-8}$ and $.96^8>1/2$,
\begin{equation}\label{eq:length}
 P^{-8}\lesssim|\W V_{\ii}|\lesssim P^{-8}(.96)^{-8q}\le2NP^{-8}.
\end{equation}

\newpage
\subsection{Index separation and the tilt}\label{sec:tilt}
Lemma~\ref{lem:rates} gives an upper bound on distances within an index. To separate different indices, we need a lower bound on the signal that survives the same contractions. We first rule out cancellation between the two pilot contributions and then convert the surviving scalar gap into an angular gap.
\begin{lemma}[Separation of the scalar coordinate]\label{lem:gap}
At the input to the tilt, with high probability, regular positives of different indices have $\omega$-gap at least $N^{-7}$. For a common index both the $\omega$-gap and the unit distance are $O(N^{-8})$. The two pilots have $\omega$-gap at least $N^{-C}$.
\end{lemma}
\begin{proof}
Consider $(x_a,x_b)=(s_a v',s_b v')$ for $0\le v'\le2/3$ and segments joining regular pairings to these predictions. These are feasible correlations. Pair the pilots with $v'v_h$ or a convex combination with $X$ and add an orthogonal component to give unit norm. By \eqref{eq:angles}, for $\varphi=\varphi_{M+1}$,
\[
 |x_i|\le C\rho,\qquad |x_a-x_b|\le\min(C\rho,|a-b|)=O(\varphi).
\]
Put $\theta=\arccos u,\ \delta=\arccos v$ in \eqref{eq:entry}, both of order $h_0$. Lemma~\ref{lem:angle} gives $\psi_M'(x_i)=L_M(1+O(\rho))$, $L_M=\psi_M'(0)\asymp h_0^3$, so $|\theta-\delta|\le Ch_0^2\varphi$. With $w=\varphi+\delta-\theta$, differentiation gives
\[
 \partial_v m_e=-2\delta/(\pi v^3),\qquad
 2\pi\nabla_{u,v}\RR_\varphi=
 \left(w,-2\sin(w/2)\frac{\sin(\theta+w/2)}{\sin\delta}\right).
\]
It follows that $-\partial_{x_b}m_e\asymp h_0 L_M$, $\partial_{x_a}k_e\asymp L_M$ and $|\partial_{x_b}k_e|\le CL_M$. Their variation from zero is $O(h_0^2L_M)$, since $w/\varphi=1+O(h_0^2)$, each angle changes by $O(h_0^2\rho)$, and differentiating $1/v$ in $k_e$ costs $O(h_0\varphi L_M)$. Thus regular entry coordinates differ from their predicted values by $O(N^{-8})$.

Let $m',k'$ be the slopes of $m_e,k_e$ along the line at zero. Since $m_e$ depends only on $x_b$, the triangular derivative bounds and \eqref{eq:pair} imply
\[
 B_*=|m'|+|k'|\ge ch_0 L_M (|s_a|+|s_b|)\ge c'h_0L_M\rho^2.
\]
After the first $\AAmp$, \eqref{eq:maps} gives $x^+=\mathrm{const}-\log(\Lambda_e^2+m_e)-\log H(\xi_1)$. Using $\Lambda_e\asymp1$, $m_e=O(h_0^3)$, $k_e=O(h_0^2)$ and $(\log H)'(0)=-3/2$, we obtain uniformly
\begin{equation}\label{eq:slope}
 -\Lambda_e^2\,\frac{dx^+}{dv'}=m'-\tfrac32\Lambda_e k'+O(h_0 B_*),
 \qquad \left|\frac{d\xi^+}{dv'}\right|\le Ch_0 B_*.
\end{equation}
In the error we used $h_0^2L_M\sum_i |s_i|\le Ch_0 B_*$.

\emph{Avoiding cancellation.}
Condition on $I_a$ and all magnitudes $|u_j^0|$. This fixes $W_0$, hence $Q_i^\circ,d_i$. By \eqref{eq:entry}, $\Lambda_e$ is a fixed positive multiple of $W_+^2$. On the indicated bounded range of $\Lambda_e$, the event
$|m'-(3/2)\Lambda_e k'|\le C_3 h_0 B_*$ forces $|k'|\gtrsim B_*$ and confines $\Lambda_e$ to an interval of length $O(1/q)$. With high probability $W_0^2$ is near $1/2$ and $r_0\asymp q$ magnitudes on $I_a$ are at least one. Fix all other signs. Turning one of these $r_0$ signs positive increases $\Lambda_e$ by at least $c/q$. Generate the fair signs by a uniform random ordering and an independent $\mathrm{Bin}(r_0,1/2)$ prefix length, marking this prefix positive. For every order only $O(1)$ lengths hit the interval. The largest binomial atom is $O(q^{-1/2})$ by Stirling's formula. This estimate is made before intersecting with the other good events.

\emph{Propagating the gap.}
Outside that event, for large fixed $C_3$, \eqref{eq:slope} gives a derivative of constant sign and magnitude at least $ch_0B_*$ which dominates the derivative of $\xi^+$. Thus $|\Delta\xi|\le|\Delta x|$ along the predicted pairs. Each block preserves this inequality and gains at least $.97$ on $|\Delta x|$ by integrating \eqref{eq:deriv} on the joining segment. The first component of this directional derivative has constant sign because its leading term is $-2\kappa\Delta x$ and the error is $O(h_0|\Delta x|)$. As $.97^{16}>2^{-3/4}$, $\omega=\Omega e^{2x}$ and the grid spacing is $1/(128N^4)$, the predicted gap is at least
\[
 ch_0 B_* N^{-3/4}N^{-4}\ge c'h_0^5 N^{-27/4}>2N^{-7}.
\]
The $O(N^{-8})$ entry errors remain small by contraction. For a common index use \eqref{eq:rates} and $2^{-K/2}\le N^{-8}$. For $b$, the predicted $(m_e,k_e)$ is $(0,0)$, whereas for $a$ it is $(\Theta(\varphi^3),\Theta(\varphi^2))$ by \eqref{eq:R} and $M_2(-\cos\varphi)\asymp\varphi^3$. Thus $k_e$ dominates at the first $\AAmp$, giving $|\Delta x|\asymp\varphi^2$ and $|\Delta\xi|\le Ch_0|\Delta x|$. The same propagation and \eqref{eq:angles} give a polynomial gap.
\end{proof}

\topic{From the scalar to an angle}
Write $l_X$ for the unit direction after the tilt $i=J-1$. The common vector $Y_c=\sqrt2\,\Lambda P^{c_i}[-D_i]_+$ satisfies
\begin{equation}\label{eq:tilt}
 \begin{gathered}
 |Y_c|\asymp P^{1/4},\qquad |Y-Y_c|\le C,\qquad |Y|,r\asymp P^{1/4},\\
 \ip{A_i}{l_X}=O(\Del),\qquad \ip{B_i}{l_X}=O(P^{-.735}).
 \end{gathered}
\end{equation}
Indeed \eqref{eq:stripmoments} gives $|Y_+|\asymp P^{1/4}$ and the hinge is Lipschitz with $\nm{H_i'}=O(1)$. For $A_i$, \eqref{eq:adjrow} gives $[Z_a]_+\le CP^{-.49}|E|$ on the support of $Y_c$. For $B_i$ use \eqref{eq:support} below. In fact
\begin{equation}\label{eq:lip}
 |l_X-l_{X'}|\asymp\Del |z-z'|.
\end{equation}
The upper bound uses the common shift. For the lower bound restrict to $Z_a,Z<0$, where $Z=H_i\bar B_{i-1}$ and both updates vanish. Use $|[u]_+-[v]_+|\ge |u-v|\one_{\{u+v>0\}}/2$ and \eqref{eq:sector} at the normalized midpoint with direction $z-z'\perp B_{i-1}$. The restricted norm of $(Y-Y')/|Y|$ is at least $c\Del |z-z'|$. Replacing the denominator on $Y'$ by $|Y'|$ costs $O(\Del^2|z-z'|)$ since its restricted norm is bounded. This proves \eqref{eq:lip}. Since $|z|\asymp1$, the tilt list has diameter $O(\Del)$, with pilot distance $\ge\Del N^{-C}$. Its regular groups have diameter $O(\Del N^{-8})$ and mutual distances at least $c\Del N^{-7}$.

\subsection{Expansion and transport of the tests}\label{sec:expansion}
We compare the expansion with the ReLU kernel on the tilt directions and show that the quadratic tests of Proposition~\ref{prop:class} can be read by linear forms on those directions. The following comparison avoids any dependence on the size of the list.
\begin{lemma}[Transfer between Gram matrices]\label{lem:gram}
Let two finite lists in Hilbert spaces have corresponding Gram entries within $\delta$. A linear functional of norm at most $R$ on one list has a counterpart of norm at most $R$ on the other whose evaluations differ by at most $R\sqrt\delta$ everywhere.
\end{lemma}
\begin{proof}
Otherwise a hyperplane separates the desired vector of evaluations from the evaluations of the second ball plus a closed cube of radius $R\sqrt\delta$. For separating coefficients $w_i$ the two corresponding linear combinations of list elements have squared norms differing by at most $\delta(\sum_i|w_i|)^2$. Their norms therefore differ by at most $\sqrt\delta\sum_i|w_i|$, contradicting strict separation.
\end{proof}

\topic{The expansion}
Let $G_J$ be the Gaussian completion of \eqref{eq:completion} and $\check x_X=\sqrt2[G_Jl_X]_+$. Then
\begin{align}
 \left|\ip{\check x_X}{\check x_{X'}}-\psi(\ip{l_X}{l_{X'}})\right|&\le P^{-8},
 &|\W x_X-\check x_X|&\le CP^{-.48},\label{eq:expand}\\
 \ip{A_J}{\W x_X}&=1/\pi+O(\Del),&
 \ip{B_J}{\W x_X}&=|B_J|/\pi+O(P^{-.48}).\label{eq:pairout}
\end{align}
Expose the expansion residual last among the first $J$ matrices, so the tilt list is fixed. Apply the fixed-dimensional estimate after Lemma~\ref{lem:uniform} with the two saved columns and at most two fresh columns per pair. For any tilt gate $I$ allowed by \eqref{eq:support}, including its perturbations,
\begin{equation}\label{eq:expandop}
 \nm{(\W H_J-G_J)I}\le CP^{-.48}+CP^{.02}|IB_{J-1}|\le C'P^{-.48}.
\end{equation}
This follows from \eqref{eq:completion}, \eqref{eq:first}, \eqref{eq:hat} and $|IB_{J-1}|\le CP^{-.735}$. Since $Il_X=l_X$, normalization proves \eqref{eq:expand}, with length factors $1+O(P^{-.48})$. Applying the calculation to the two old readings with \eqref{eq:tilt}, $\psi(0)=1/\pi$ and the $O(P^{-.48})$ correction in \eqref{eq:bpass} gives \eqref{eq:pairout}, including $|B_J|=|B_{J-1}|+O(P^{-.48})$. The diameter follows from $\psi(v)\ge v$. Combining \eqref{eq:length}, \eqref{eq:tilt} and \eqref{eq:expand} gives the claimed bounds on $\W R_X$ with slack.

\begin{lemma}[Transport of the quadratic tests]\label{lem:tests}
There are linear forms $L_j$ on the tilt space with $\nm{L_j}\le P^{1/4}N^C$, $|L_j(l_X)|\le N^C$ and $|L_j(l_a)|+|L_j(l_b)|\simeq0$. Off the pilots,
\[
 L_{j(X)}(l_X)\ge4\quad(h(X)=1),\qquad
 L_j(l_X)\le-4\quad(h(X)=-1,\ \text{all }j).
\]
\end{lemma}
\begin{proof}
At the prefix use $(1-\ip X a)(1-\ip X b)p_j^*(X)$, a degree-four polynomial with absolute coefficient sum $N^{O(1)}$. If $\psi_M(t)=\sum_s c_s t^s$, the direct sum of $\sqrt{c_s}u^{\otimes s}$ realizes this kernel. On the cube the orthonormal coordinates are $X_i/\sqrt n$, so each monomial through degree four costs at most $n^{s/2}/\sqrt{c_s}=N^{O(1)}$ by Lemma~\ref{lem:angle}. Lemma~\ref{lem:gram} and the prefix Gram bounds give the tests at entry with errors $O(P^{-c})$. The two pilot queries are within $O(P^{-c})$ of $\bar A_M,\bar B_M$. The two zeros and \eqref{eq:angles} let us project the tests off their plane with an error of this order. Every nonpilot has distance at least $N^{-C}$ from the plane since some projected test has magnitude at least $8/n^2$ there.

From entry through tilt write $U_a$ for the incoming query at $a$, and $L_U=H_iU$. Transport the representing vector $v$ by
\[
 \mathcal A=\{Z_a<0,Z<0,L_{U_a}>0\},\qquad v'=2\one_{\mathcal A} H_i v ,
\]
omitting the last restriction at entry. On these rows both updates vanish. Thus $v'$ is orthogonal to $A_i,B_i$. At entry $|v'|\le C|v|$ and subsequently $|v'|\le(1+O(P^{-c}))|v|$ by \eqref{eq:sector} without the extra old sign. In the Gaussian integral the reading $H_i v$ is independent of the two old readings. Lemma~\ref{lem:uniform} and \eqref{eq:ibp} give
\begin{equation}\label{eq:transport}
 \sqrt2 r\ip{v'}{U^+}\simeq a_U\ip{v}{U}+b_U\ip v{U_a},
 \qquad a_U=4\Pr(\mathcal A,L_U>0),\quad
 0\le b_U\le 2|U-U_a|/\pi .
\end{equation}
Here $b_U=0$ at entry. Also $a_U\le1$ by $t\ge0$. For $U=U_a$ the second term vanishes, so $\ip v{U_a}\simeq0$ persists since $\sqrt2 r\ge1$ up to the stated errors after entry. We can therefore drop that term everywhere.

At entry $a_U\ge N^{-C}$ off the pilots. Indeed, with $\delta$ the distance to their plane, the standard normal in that plane has norm at most $\delta/2$ and both readings negative with probability at least $c\delta^2$ since the angle is small. The independent residual of standard deviation $\delta$ then suffices with constant probability. Later
$a_U=p_0(\ip{U_a}U)+O(h_0)$ because the old signs disagree with probability $O(h_0)$ and both queries have $O(P^{-c})$ projections on $\bar B_{i-1}$. Removing these projections costs the corresponding Gaussian wedge probabilities.

Scale the last test by $P^{1/4}$ to compensate for the tilt. The multipliers in \eqref{eq:transport} have bounded products on all subintervals and full product at least $N^{-C}$ off the pilots. Indeed $p_0\ge1/2$ on the nonnegative query pairs, and the deficits from one sum to a bounded quantity by \eqref{eq:rates}, as do the $O(h_0)$ errors. The factors $\sqrt2 r$ are one on $\AAmp$ up to $O(P^{-c})$ and have product $\kappa^{-1/2}$ up to this error on each $\CC$ chain. This is an absolute constant per block and there are $O(\log N)$ blocks. The initial two factors $1-\ip X a,1-\ip X b$ have product at least $4/n^2$ off the pilots. Summing the errors and multiplying by a sufficiently large fixed power of $N$ gives the inequalities. The diameter $O(\Del)$ and the values at the pilots bound the remaining evaluations.
\end{proof}

\newpage
\subsection{Localization and the full-cube separator}\label{sec:separator}
The gap between $\Del N^{-8}$ and $\Del N^{-7}$ determines the scale on which to localize the tests. A kernel of degree $\asymp P^{1/2}N^{15}$ resolves distances of order $\Del N^{-15/2}$, strictly between those two scales.

\begin{proof}[Completion of Proposition~\ref{prop:geometry}]
Write $\psi(t)=\sum c_jt^j$. For an integer $D\ge1$ and unit center $v$, define
\[
 b(t)=\sum_{k=D}^{2D-1} c_{2k}t^{2k},\qquad
 K_{v,D}(l)=b'(\ip v l)/b'(1).
\]
For $t=\ip v l\in[0,1]$, the kernel is a weighted average between $t^{4D-3}$ and $t^{2D-1}$. It exceeds $1/2$ when $D|v-l|^2=o(1)$ and is at most $e^{-c'N}$ when $D|v-l|^2\ge cN$. Let $\Phi$ contain just these tensor degrees. Differentiating $\ip{\Phi(u)}{\Phi(u')}=b(\ip u{u'})$ in one and then both arguments yields
\begin{align*}
 \ip{\partial_w\Phi(v)/b'(1)}{\Phi(l)}&=\ip w l K_{v,D}(l),\\
 \left|\frac{\partial_w\Phi(v)}{b'(1)}\right|^2
 &=\frac{b'(1)|w|^2+b''(1)\ip{w}{v}^2}{b'(1)^2}
 \le C\big(D^{1/2}|w|^2+D^{3/2}\ip{w}{v}^2\big).
\end{align*}
Indeed $\psi''(t)=1/(\pi\sqrt{1-t^2})$ and Stirling's formula give $c_{2k}\asymp k^{-5/2}$, $b'(1)\asymp D^{-1/2}$ and $b''(1)\le4Db'(1)$. The constant one costs $\sqrt\pi$ in the full feature space.

Choose one center $v_j$ from each nonempty regular group. With $D=\lceil P^{1/2}N^{15}\rceil$ put
\[
 L(l)=-1+\sum_j L_j(l)K_{v_j,D}(l).
\]
By \eqref{eq:lip} and Lemma~\ref{lem:gap}, the matching factor is at least $1/2$ and all nonmatching factors are exponentially small on regular positives. On negatives every factor is nonnegative, and the tests are negative off the pilots and negligible at the negative pilot. Lemma~\ref{lem:tests} thus gives margin at least $1/2$ on these points. The total norm cost is at most $(D^{1/4}P^{1/4}+D^{3/4})N^C\le P^{3/8}N^C$.

Opposite labels imply $|l_X-l_{X'}|\ge\Del N^{-C_0}$ for an absolute $C_0$. For a positive nonpilot use its own test and the norm bound. For the positive pilot and a negative nonpilot use any test. For the two pilots use \eqref{eq:lip} and Lemma~\ref{lem:gap}. Let $\mathcal U$ be the exceptional positives, including the positive pilot. For $D'=\lceil P^{1/2}N^{2C_0+2}\rceil$ and $R=1+\max_X|L(l_X)|\le N^C$ add
\[
 R\sum_{X\in\mathcal U}\ip{l_X}l K_{l_X,D'}(l).
\]
Each unscaled term is nonnegative, is one at its own point and is exponentially small on every negative. There are only $N^{O(1)}$ terms. The full margin is at least $1/3$, at norm cost at most $P^{3/8}N^C$. Orient by the first label and scale to margin two. Lemma~\ref{lem:gram} applied to \eqref{eq:expand} and the direction error there cost at most $CP^{3/8}N^C(P^{-4}+P^{-.48})=o(1)$. Finally $\sqrt q P^{3/8}N^C\le\Sig/N$ for large fixed $p$. This proves \eqref{eq:margin}.
\end{proof}

At the reference state, the directions have diameter $O(\Del)$ and a single vector of norm at most $\Sig/(N\sqrt q)$ separates the entire cube with unit margin. We next show why this margin remains useful as SGD continues to update every layer.

\newpage
\section{From a moving representation to a risk bound}\label{sec:training}
The key comparison is between the size of the separator and the motion of the features. The separator costs at most $P^{3/8}N^C$ in norm. A cumulative update budget of $P^{2/5}$ will suffice to control progress, and within that budget each direction moves by only $O(P^{-1/2})$. The strict inequalities $3/8<2/5<1/2$ leave room for all three estimates to hold at once.

\subsection{Stability of the hidden representation}\label{sec:stability}
Let $\zeta_i=1$ except for $\zeta_{J-1}=\Del$. For $0\le r_{\rm box}\le1$ consider the neighborhood
\begin{equation}\label{eq:box}
 H_i=\W H_i+F_i,\qquad \hs{F_i}\le r_{\rm box}P^{.01}\zeta_i/w_i
 \qquad(1\le i\le J).
\end{equation}
Dots denote a variation computed with the prescribed ReLU derivative, including at ties.
\begin{lemma}[Stability under hidden updates]\label{lem:motion}
With high probability, simultaneously on \eqref{eq:box} for every query,
\begin{align}
 P^{-8}\le R_X&\le P^{-7},\qquad |x_X-\W x_X|\le Cr_{\rm box}P^{-1/2},\label{eq:move}\\
 |\dot R_X|/R_X+|\dot x_X|&\le P^{.005}\zeta_i\hs{\dot H_i}
 \quad\text{for a variation at layer }i.\label{eq:derivative}
\end{align}
\end{lemma}
\begin{proof}
In the prefix the original gated covariance is $\Id/2$ up to $O(P^{-c})$ on every unit input by symmetry and Lemma~\ref{lem:uniform}. The changes, including $F_i$, have norm at most $P^{-10}$. The gate perturbation estimate of Appendix~\ref{app:gauss} preserves this bound up to $O(P^{-c})$. Hence each length factor is $1+O(P^{-c})$, incoming variations gain at most $1+O(P^{-c})$, and direct variations cost a bounded factor.

From entry to tilt write $V_{i-1}=\ell z$ in \eqref{eq:coords}, with $\ell=\ip{B_M}{V_M}$ at entry. In \eqref{eq:Y} replace $H_i'$ by $G'=H_i'+F_i$. The perturbation is bounded by $P^{-.31}$ through $\ii$, and by $C\Del\le P^{-.2}$ at tilt. Then $V_i=\ell Y$ and, through $\ii$,
\[
 \ell^+=\ell g/\mu_{i+1},\qquad z^+=\mu_{i+1}Y/g.
\]
Work locally where all incoming $\log\ell,z$ through the tilt differ from reference by at most $P^{-.1}$. The ratios $g=\mu_{i+1}\ell^+/\ell$ and $r=|V_i|/|V_{i-1}|$ through $\ii$ then have relative changes $O(P^{-.1})$.

The fixed projection implies $\dot z\perp B_{i-1}$ and makes the shift constant. With current gate $I$ and $D=\max(|\dot\ell|/\ell,|\dot z|/|z|)$ we obtain
\[
 \dot Y=\sqrt2 I(G'\dot z+\dot H_i z),\qquad
 D^+\le\max(D,|\dot Y|/|Y|)+|\dot g|/g.
\]
At entry the coordinate change has bounded cost by \eqref{eq:entrypair}. Put $s=\sigma P^{-j_i}$ as in Appendix~\ref{app:strip} and $I_+=I\one_{\{\wt Z_i>0\}}$. Since $B_i$ vanishes elsewhere on the active rows, \eqref{eq:support} gives
\[
 \frac{|\dot g|}{g}\le
 \frac{CP^{3j_i-c_i}s^{3/2}}g
 \big(\nm{I_+G'}|\dot z|+\hs{\dot H_i}|z|\big).
\]
On $\EE,\CC$ the powers cancel, giving $O(P^{-c}D+\hs{\dot H_i})$. On $\CC$ with no direct variation, \eqref{eq:sector} and \eqref{eq:recur} imply
$|\dot Y|/|Y|\le(1/(\sqrt2 r)+O(P^{-c}))D\le(1+O(P^{-c}))D$.
Thus the long $\CC$ chains have bounded gain. Entry and direct variations on $\CC$ cost bounded factors.

On $\AAmp$, $g\asymp |z|^3$ with absolute constants by \eqref{eq:stripmoments} and the local bounds. Since $\nm{I_+G'}\le C\sqrt s$, we have
\[
 |\dot g|/g\le CD+CP^{j_i/2}\hs{\dot H_i}/\sqrt{|z|}.
\]
Here $r\simeq1/\sqrt2$, $\omega\ge\Omega/3$, and $\nm{G'}\le C$. Propagation costs an absolute constant, and direct variation costs $O(P^{.00125})$. At the tilt \eqref{eq:tilt} gives
\begin{equation}\label{eq:tiltvar}
 |\dot U^+|\le|\dot Y|/|Y|\le C\Del\big(|\dot z|+\hs{\dot H_i}\big).
\end{equation}
The relative length variation adds at most $|\dot\ell|/\ell$. Even at ties $I\dot U^+=\dot U^+$, so \eqref{eq:expandop} bounds the expansion on these variations. Its length stays bounded below since the tilt direction is within $O(\Del)$ of reference and $\nm{\W H_J}=O(P^{.02})$. Direct variations there also cost a bounded factor.

Only $K+1$ layers of type $\AAmp$ can incur a constant gain repeatedly. Their product is $N^C$ for absolute $C$, so $N^C P^{.00125}\ll P^{.005}$ for large $p$. This gives \eqref{eq:derivative} locally with slack. Integrate along a line from the reference. Through $\ii$, the total change of $\log\ell,z$ is bounded by
\[
 r_{\rm box}\sum_{i\le\ii} P^{.015}/w_i\le r_{\rm box}P^{-.30}.
\]
Before normalization the path has finitely many polynomial pieces. The prescribed derivative gives zero on identically zero gates. The normalized paths are absolutely continuous up to any first exit, so the strict bound excludes exit. The tilt and expansion perturbations have size $O(r_{\rm box}\Del)$ and $O(r_{\rm box}P^{-.97})$, respectively. By \eqref{eq:tiltvar} and \eqref{eq:expandop}, the two outgoing directions move by $O(r_{\rm box}\Del^2)$. The length bounds now follow from \eqref{eq:length}, \eqref{eq:tilt} and \eqref{eq:expand}.
\end{proof}

\subsection{The last hidden layer and a positive-response row}\label{sec:last}
The direction bound in Lemma~\ref{lem:motion} controls motion in the hidden space. To track progress in the last hidden layer, we also need a row whose response is positive on every reference direction and a bound on how its response changes along the trajectory.
\begin{lemma}[A row with positive response]\label{lem:last}
Put $r_*=\gamma/\bs$. With high probability there exist disjoint sets $E,D$ of the last $q$ rows and a vector $l$ supported on $E$ with $l_j\ge q^{-2}$ there and $d=|l|^2\asymp1$. Let $\Pi$ project onto vectors supported on $E\cup D$ orthogonal to $l$, and let $W=\gamma\Pi\W B$. On these rows,
\begin{equation}\label{eq:last}
 \W B=lv_*^*+W/\gamma,\qquad |v_*|\le C,\qquad
 \nm{\W u_E+l}_\infty\le CP^{-8},\qquad |\W u_D|\le2 .
\end{equation}
For every $x=x_X$ in \eqref{eq:box}, $\ip{v_*}x=t_0+O(1/(N\Sig))$ for one $t_0\in(.25,.4)$ and $\W Bx\le-cq^{-2}$ outside $E\cup D$. Moreover
\begin{align}
 \nm W&\le C\sqrt P,\qquad
 \nm{W\W x_X}_\infty\le P r_*,\qquad
 \nm{W(x_X-\W x_X)}_\infty\le r_{\rm box}/(N\Sig),\label{eq:W}\\
 &\exists j\in D:\quad 1\le\W u_j\le2,\qquad
 (W\W x_X)_j\ge cr_*\quad\text{for every }X.\label{eq:row}
\end{align}
\end{lemma}
\begin{proof}
Write $A=A_J,V=B_J$ and choose
\[
 E=\{I_a=0,I_b=1,u^0<0\},\qquad D=\{I_a=I_b=0\},\qquad l=-\one_E u^0 .
\]
In \eqref{eq:bpass} at $*$ take $Z_*^0<0$ close enough to zero, $Z_*^1>1$, $u^0<-1$. This fixed rectangle works for all pilot correlations in the compact interval of \eqref{eq:pilotcorr}. It has constant positive probability, so the binomial lower-tail bound and \eqref{eq:marks} give $d\asymp1$ with high probability. On $D$ both adjoints vanish and $\W u=u^0$. On $E$, $D_*^0=0$, $D_*^1=-l$ exactly and $\W u=-l+O(P^{-8})$ coordinatewise by \eqref{eq:hatlast}. Thus \eqref{eq:last} holds with
\[
 v_*=V+H_*^*l/(\bs d),\qquad |v_*-V|\le CP^{-1/2}.
\]
The bound $\nm{H_*/\bs}=O(P^{-1/2})$ in Appendix~\ref{app:passes} also gives $\nm W\le C\sqrt P$, since $\Pi$ kills the adjoints. By \eqref{eq:pairout} and \eqref{eq:move},
\[
 \ip{v_*}x=\ip{V}{x}+O(P^{-1/2})=|V|/\pi+O(P^{-.48}),\qquad
 \lambda_0\ip{A}{x}=1/(2\pi)+o(1).
\]
Take $t_0=|V|/\pi\in(.25,.4)$. On $I_a$, the second gate tests $u^0>0$ and the leading term of $\W Bx$ is $u^0\lambda_0\ip{A}{x}-[u^0]_+\ip{V}{x}$. On $\{I_a=0,I_b=1,u^0>0\}$ it is $-u^0\ip{V}{x}$. Equation~\eqref{eq:marks} and $\sqrt q\nm{H_*/\bs}=o(q^{-2})$ give the claimed negativity.

\emph{The reference list.}
By \eqref{eq:completion}, $W/r_*=\Pi H_*=\Pi G_*$. Given both passes and all earlier matrices, its known part on the right pilot plane has norm $O(1)$ by the norms of $Z_*^0,Z_*^1$. The residual is fresh and $\W x_X$ is fixed. Normal tails over $q2^n$ coordinates give the middle bound of \eqref{eq:W}. A positive fraction of rows have $1\le u^0\le2$ and $-2\le Z_*^0,Z_*^1\le-1$. They belong to $D$. Fix one reference direction as anchor. By \eqref{eq:pairout} its squared projection onto the pilot plane is $2/(\pi^2(1+\xi))+o(1)$, where $\xi=\ip{\bar A}{\bar V}>0$. This is bounded away from one. On the indicated rows the known means are bounded and the residual readings are independent normals of variance bounded below. Except with probability $e^{-\Omega(q)}$ at least one exceeds one in these units. The differences from the anchor are uniformly $o(1)$ on these rows by the $O(\Del)$ diameter and a Gaussian union bound using $\log(q2^n)=o(P^{.1})$. This proves \eqref{eq:row}.

\emph{Adaptive changes.}
Restore only the expansion matrix to $\W H_J$. This changes the direction by $O(r_{\rm box}P^{-.97})$, hence the reading in maximum norm by $O(r_{\rm box}\sqrt qP^{-.47})$. Put $d_0=m_{J-1}\asymp m/P^{.98}$. The fixed expansion has at most $\sum_{k\le d_0}\binom mk\le(m+1)^{d_0}$ linear regions. Each new hyperplane adds at most the number of regions cut out on it by the earlier ones, giving the bound by induction, with boundaries covered by continuity. Differences of normalized outputs therefore belong to at most $(m+1)^{2d_0}$ sums of two image subspaces with dimension at most $2d_0$ per sum.

These spaces are fixed before the last residual is exposed. On each, a row of $W/r_*$ has known dual norm $O(\sqrt q)$ and residual covariance at most the identity. A chi-square tail and a union bound give, simultaneously on their union,
\[
 \nm{Wv}_\infty\le Cr_*(\sqrt q+\sqrt{d_0\log m})|v|\le P^{.01+o(1)}|v|.
\]
Apply this to the restored direction minus $\W x_X$, whose norm is $O(r_{\rm box}P^{-1/2})$ by \eqref{eq:move}. Both errors together are at most $r_{\rm box}/(N\Sig)$ since $N\Sig\sqrt qP^{-.47}=o(1)$.
\end{proof}

\subsection{Controlling cumulative updates}\label{sec:cumulative}
Consider any continuation after the switch on the events above. For $V_J=Rx$, set
$\delta=\gamma R\lambda$ and $\mathcal S=\gamma\F(x)$. The normalized equations read
\begin{equation}\label{eq:tailupdate}
 f=(\fs/\gamma)R\mathcal S,\qquad
 \Delta u=\delta[Bx]_+,\qquad\gamma\Delta B=\delta(Iu)x^* .
\end{equation}
All sums in the next lemma start immediately after the switch and exclude the switch itself.

\begin{lemma}[Bound on cumulative motion]\label{lem:energy}
For every continuation up to time $T$, the hidden weights stay in \eqref{eq:box} and $\Sigma=\sum|\delta|<\Sig$.
\end{lemma}
\begin{proof}
Write $z=\sum\delta$. On $E\cup D$ decompose
\[
 u=kl+u_\perp,\qquad B=lv_\parallel^*+(W+M)/\gamma,\qquad
 \Pi u_\perp=u_\perp,\quad \Pi M=M.
\]
Here $M$ is the accumulated matrix change in the projected coordinates. Initially $k=-1+O(P^{-8})$ and $|v_\parallel-v_*|+\hs{M}\le m^{-2}$ by Proposition~\ref{prop:geometry} and \eqref{eq:last}. When $\one_E\le I\le\one_{E\cup D}$, the gate fixes $l$ and commutes with $\Pi$. With $t=\ip{v_\parallel}x$ and $s=(W+M)x$,
\begin{equation}\label{eq:decomp}
\begin{aligned}
 \mathcal S&=\gamma dkt+\ip{Iu_\perp}s,\qquad&
 \Delta k&=\delta t,\qquad &\Delta v_\parallel&=(\delta k/\gamma)x,\\
 \Delta M&=\delta(Iu_\perp)x^*,&
 \Delta u_\perp&=(\delta/\gamma)Is .
\end{aligned}
\end{equation}

Stop provisionally at $\Sigma\ge\Sig$, $|k|+\hs{M}\ge\log P$, or exit from \eqref{eq:box} at radius one. Use the pre-step bounds through the increment into a possible stop. Then $|\delta|\le P^{-5}$ and $\nm s_\infty\le C\sqrt q\log P$ by \eqref{eq:W}. Summing \eqref{eq:decomp} over absolute mass at most $\Sig+P^{-5}$ gives
\[
 |v_\parallel-v_*|+|u_\perp-\Pi\W u|=O(P^{-1/2}),\qquad
 t=t_0+O(1/(N\Sig)).
\]
These estimates prove the assumed gate inequalities by induction. On $E$, $l_j\ge q^{-2}$ dominates the remainder. Outside $E\cup D$ the initially negative rows stay unchanged. In particular $|u_\perp|=O(1)$.

\topic{Calibration}
Until and including the first crossing of $-1/\sqrt\gamma$ by $k$ from below, $\mathcal S\le-c\sqrt\gamma$ before each step. If no crossing occurs use the entire interval. Each oriented negative has $|\lambda|\le T^{-10}$ since $\fs R/\sqrt\gamma\gg\log T$. The total absolute mass of all such steps is at most $T^{-8}$. Every oriented positive raises $k$ by at least a constant times $\delta$, with overshoot $O(P^{-5})$ at crossing. Hence $\Sigma,|k|,\hs{M}$ are bounded in this interval.

\topic{Energy and hidden motion}
At crossing $\mathcal L=(\hs{M}^2+\gamma dk^2)/2=O(1)$. Expanding the squares in \eqref{eq:decomp} yields
\[
 \Delta\mathcal L=\delta\big(\mathcal S-\ip{Iu_\perp}{Wx}\big)
       +\tfrac12\delta^2\big(|Iu_\perp|^2+\gamma dt^2\big).
\]
Except for $\delta\mathcal S$, the absolute sum is $O(\Sigma/(N\Sig))=O(1/N)$ by \eqref{eq:W} and $\gamma P^{-5}\ll1/(N\Sig)$. The logistic gain satisfies $[f\lambda]_+\le2|\lambda|\log T+T^{-1}$, by separating $yf\le2\log T$ from larger signed scores. Since $\sum|\lambda|\le P^8\Sigma/\gamma$,
\[
 \sum[\delta\mathcal S]_+=\frac{\gamma^2}{\fs}\sum[f\lambda]_+
 \le\frac{\gamma^2}{\fs}\left(1+\frac{2P^8\Sigma\log T}{\gamma}\right)=o(1).
\]
Here $\fs=\sqrt m\,N^{O(1)}$ with $\fs/\sqrt m$ bounded below by an inverse polynomial. Thus $\mathcal L=O(1)$ and the norm stop cannot occur.

Now $B^*Iu=dkv_\parallel+(W+M)^*Iu_\perp/\gamma$ has norm $O(1)$ initially and $O(P^{-1/2})$ after crossing. Using $\dot V_J=R\dot x+x\dot R$ in \eqref{eq:normalized} and \eqref{eq:derivative} gives
\[
 \hs{\Delta H_i}\le (|\delta|/w_i)P^{.005}\zeta_i |B^*Iu|.
\]
The sum of $|\delta|\,|B^*Iu|$ is $O(\min(1,\Sigma))$. Since $P^{.005}=o(P^{.01})$, the box remains strict, even at radius
\begin{equation}\label{eq:radius}
 r_{\rm box}=\min(1,\Sigma+r_*).
\end{equation}
This includes the initial $m^{-4}$ error since $w_i\le2P^{40}$ and $r_*=m^{-1/2+o(1)}$.

\topic{Persistent activity and progress}
Before crossing $z\ge\Sigma-2T^{-8}$. Afterwards, \eqref{eq:decomp} and the energy bound give $k=-1+t_0z+O(1/N)=o(1)$. Thus $z\ge c\min(1,\Sigma)-o(r_*)$ throughout. Use row $j$ of \eqref{eq:row}. Its output weight stays within $O(\sqrt qP^{-1/2})$ of $\W u_j$, and any two observed directions have inner product $1-O(P^{-1/2})$ by \eqref{eq:move} and the reference diameter. If this row has been active at all preceding steps, then
\[
 \gamma(Bx)_j=(Wx)_j+(Mx)_j
 \ge cr_*+\W u_j z-O(r_{\rm box}/N)-o(r_*)\ge c'r_{\rm box}>0 .
\]
Indeed the initial term uses \eqref{eq:W}, and the sum in \eqref{eq:decomp} incurs error $O(\sqrt q P^{-1/2}\Sigma)=O(r_{\rm box}/N)$ since $\Sigma/\Sig\le2r_{\rm box}$. This proves strict activity by induction starting at $\Sigma=0$.

By \eqref{eq:margin} and \eqref{eq:move}, the separator still has margin at least $1/2$. Since $\delta$ has the oriented label's sign and $(u_\perp)_j\ge1/2$, every step raises $(Mv)_j$ by at least $|\delta|/4$. Consequently
\[
 \Sigma/4-o(1)\le(Mv)_j\le C\sqrt q\,|v|\le C\Sig/N .
\]
This excludes the remaining stop and proves the lemma.
\end{proof}

This completes the deterministic analysis of the trajectory. Conditional on the pilot estimates, Lemma~\ref{lem:energy} controls every continuation after the switch. It remains to turn this cumulative bound and the same-label estimate into a population risk bound for the predictor in \eqref{eq:tail}.

\newpage
\subsection{From the online trajectory to population risk}\label{sec:risk}
\begin{proof}[Proof of Theorem~\ref{thm:main}]
Proposition~\ref{prop:class} supplies the class. Proposition~\ref{prop:geometry} specifies its learner, with $m\le ST\le(J+2)m^3$. This gives \eqref{eq:gap}. For the risk use the original labels and set $L_t(x)=\ell(h(x),f_{\vartheta_t}(x))$. Let $X_T=X$ denote the independent test example, with no update at $T$. Define
\[
 C_t=\sum_{s=1}^{t-1}L_s(X_s)\quad(1\le t\le T+1),\qquad
 \mathcal G=\left\{\max_{\substack{1\le t\le T\\x\in\X}}(C_t+L_t(x))\le T^{3/4}\right\}.
\]
Condition on the training examples to fix the pilots independently of initialization. With failure probability $O(q^{-1/2})$ the preceding events hold, using only the first-pilot assertion if no switch occurs. From time one, all scores are $O(\fs)$ by Proposition~\ref{prop:geometry} and \eqref{eq:decomp}. Hence $\max_x L_t(x)=O(1+\fs)$ and $L_t(X_t)\le C(1+\fs)|\lambda_t|$ for $1\le t<T$ by considering the two signs of the signed score. The pre-switch gains after the first step sum in modulus to at most $Te^{-c\fs}$. The switch costs at most one, and the remainder at most $P^8\Sig/\gamma$ by Lemma~\ref{lem:energy}. Thus the maximum in $\mathcal G$ is at most $(1+\fs)N^{O(1)}=T^{1/2+o(1)}$ on these events. In particular $\Pr(\mathcal G^c)=O(q^{-1/2})$.

Truncate only for the analysis, with $\Phi(c)=\min(c,T^{3/4})$. The increments $\Phi(C_t+L_t(x))-\Phi(C_t)$ are nonnegative and equal $L_t(x)$ on $\mathcal G$. A mistake, including a wrong tie, implies a nonpositive average signed score, hence mean test loss at least $\log 2$ by Jensen's inequality. Removing the event using nonnegativity \emph{before} substituting training examples gives
\begin{align*}
 |I_T|\log 2\ \Pr(\mathcal G,\ A_T(X)\ne h(X))
 &\le\sum_{t\in I_T}\E[\Phi(C_t+L_t(X))-\Phi(C_t)]\\
 &=\sum_{t\in I_T}\E[\Phi(C_{t+1})-\Phi(C_t)]\le T^{3/4}.
\end{align*}
Indeed $C_t$ and the function $L_t$ are determined before $X_t$, so the substitution holds in each unconditional expectation, trivially at $T$. As $|I_T|\ge T/2$,
\[
 \Pr(A_T(X)\ne h(X))\le\Pr(\mathcal G^c)+2T^{-1/4}/\log 2=O(q^{-1/2}).
\]
This is uniform, including a switch at the final update or no switch at all.

The constants are chosen in order. The data exponents are absolute, and the motion and transport costs use absolute gains on $O(\log N)$ blocks. Fix $p$ large enough for the comparisons with powers of $P$ and \eqref{eq:deriv}, then take $N$ sufficiently large. The events used above are combined by a union bound. Each fresh block is exposed before imposing the uniform estimates on it, as detailed in the appendices.
\end{proof}

\section*{AI Disclosure}
\addcontentsline{toc}{section}{AI Disclosure}
GPT-6.3 Astra provided the proof of the main theorem. The authors have verified the mathematical arguments and revised the exposition for clarity. The authors take full responsibility for the final text and results.

\clearpage
\appendix
\section{Gaussian moments and uniform estimates}\label{app:gauss}
We give the analytic and probabilistic estimates used in the two passes. In Gaussian calculations, coordinates are taken in orthonormal bases for the empirical inner products.

\topic{Gaussian integration}
Let $R,L,T$ be linear forms of a standard normal vector, with $L,T$ standard. Let $\mathcal S$ be determined by signs of forms orthogonal to $R$. Then
\begin{equation}\label{eq:ibp}
 \E R\one_{\mathcal S}\one_{\{T>0\}}[L]_+
 =\E(RL)\Pr(\mathcal S,L>0,T>0)+b\E(RT),\qquad
 0\le b\le\frac{\sqrt{1-(\E LT)^2}}{2\pi}.
\end{equation}
When $\mathcal S$ is the whole space use the upper endpoint. Replace the $T$ gate by a linear ramp on $(0,s)$ and integrate by parts in the $R$ direction, which fixes $\mathcal S$. The boundary coefficient is between zero and $s^{-1}\E\one_{\{0<T<s\}}[L]_+$, with equality at the upper end without extra signs. The upper bound tends to $\E([L]_+\mid T=0)/\sqrt{2\pi}$, as claimed. Without the $T$ gate the boundary term is absent. The planar angle formula gives $p_0$ in \eqref{eq:kernel}, and \eqref{eq:ibp} with $T=Z_a$, $L=Z_b$ and $R=Z_a,Z_b$ gives the other two identities.

For the perturbed moment in Section~\ref{sec:kernels}, set $d=\sqrt{1+\eps^2 c^2}$ and $z'=c/d$. Conditioning on the sign of $Z_a$ gives, with the subscript $\eps$ suppressed on $S,D$,
\begin{equation}\label{eq:perturbed}
 S=d\psi(z'),\qquad D^2=d^2 M_2(z')+M_2(-c),\qquad F_\eps=D\psi(S/D).
\end{equation}
For $\eps$ near $1/2$ and $c$ near one, $D\in(.95,1.2)$ and both $r=S/D$ and $F_\eps'/F_\eps$ lie in compact subintervals of $(0,1)$. Indeed at one conditional Jensen gives $1\le D\le d$ and Cauchy--Schwarz is strict. Differentiation in $c$ gives
\[
 S-cS'=\frac{\sqrt{1-(z')^2}}{\pi d},\qquad
 D(D-cD')=p_0(z')+p_0(-c),\qquad
 F_\eps'=p_0(r)S'+\frac{\sqrt{1-r^2}}{\pi}D'.
\]
At one $S'=p_0(z')+d'\sqrt{1-(z')^2}/\pi>0$ and $D'>0$ since $D^2>p_0(z')$. The same positive combination of $S-cS'$ and $D-cD'$ gives $F_\eps-cF_\eps'$. Continuity proves the assertions.

\begin{lemma}[Iterated ReLU kernel]\label{lem:angle}
For $\varphi^+=\arccos\psi(\cos\varphi)$, the difference $1/\varphi^+-1/\varphi$ is bounded above and below by positive constants on $(0,\pi]$. For $M\ge2$ and $|v|\le1/2$,
\[
 \psi_M'(v)\asymp M^{-3},\qquad
 \psi_M'(v)/\psi_M'(0)=1+O(|v|).
\]
All Taylor coefficients of $\psi_M$ at zero are nonnegative and those of degrees zero through four are at least $c M^{-3}$.
\end{lemma}
\begin{proof}
The map strictly decreases every positive angle and $\varphi^+=\varphi-\varphi^2/(3\pi)+O(\varphi^3)$ near zero. This proves the first assertion and \eqref{eq:angles} by iteration, using $1-z_{ab}\ge2/n$. On $(0,2\pi/3]$,
$p_0(\cos\varphi)=(\varphi^+/\varphi)^3\exp(O(\varphi^2))$. Multiply along the orbit starting at $\arccos v$. The ratios telescope and the squared angles have bounded sum, proving the derivative estimate.

The identity $\psi''(v)=1/(\pi\sqrt{1-v^2})$ gives nonnegative coefficients. This persists under composition, with convergence at the endpoints by continuity and nonnegativity. Thus $|\psi_M'(v)-\psi_M'(0)|\le2|v|\psi_M'(1/2)$. The positive coefficients of $\psi$ in degrees $0,1,2,4$ give positive coefficients in all degrees through four for $\psi_2$. In $\psi_M$ each retains at least a fraction $\psi_M'(0)/\psi_2'(0)$ by expanding the outer iterate about $\psi_2(0)$ and using the chain rule.
\end{proof}

\begin{lemma}[Adaptive Gaussian observations]\label{lem:completion}
For an initial matrix $H$ with $m'$ rows and input width $d$, let $\Pi_R,\Pi_L$ project onto the observed right and left directions, respectively. After observing actions of $H$ on the right and of $H^*$ on the left, the unobserved part has conditional law
\begin{equation}\label{eq:fresh}
 (\Id-\Pi_L)H_{\rm new}(\Id-\Pi_R)
\end{equation}
for an independent copy $H_{\rm new}$. The statement holds when each direction is chosen from previous observations and independent randomness.
\end{lemma}
\begin{proof}
In empirical orthonormal bases the entries have law $\mathcal N(0,1/m')$ independently. An action fixes a column or row in bases adapted to the observations. Induction leaves the complementary blocks conditionally independent, also across matrices. Thus the next action on one matrix has this conditional law even given the other remaining blocks.
\end{proof}

For clarity we record an explicit implementation. Orthogonalize the alternating right and left directions to obtain $r_1,l_1,r_2,l_2$, using zero for a redundant direction and omitting its observation. Write $P_j$ for projection off $r_1,\ldots,r_j$ and $w=m'/d$. Use independent standard normal arrays $Z^0,E^0,Z^1,E^1$ in order, completing projected normals with independent coordinates, or using dummy arrays for omitted observations. Then
\begin{equation}\label{eq:completion}
 G=Z^0r_1^*+Z^1r_2^*+H_{\rm new}P_2,\qquad
 H=G+\sum_{j=1}^2 l_j\big[P_j(E^{j-1}/\sqrt w-G^*l_j)\big]^* .
\end{equation}
The formula fits $Hr_1=Z^0$ for a present first direction, $Hr_2-Z^1$ along $l_1$ for a present second direction, and $P_jH^*l_j=P_jE^{j-1}/\sqrt w$ for observed left directions. It leaves \eqref{eq:fresh} on the unspecified block. In our applications $\nm{H-G}=O(1/\sqrt w)$ with high probability. Indeed
$P_jG^*l_j=P_2H_{\rm new}^*l_j+\one_{\{j=1\}}\ip{Z^1}{l_1}r_2$.
Use the normal tail on $\ip{Z^1}{l_1}$ and chi-square bounds on $E^0,E^1,\sqrt w H_{\rm new}^*l_j$, since the input widths grow. Only the right complement of $G$ remains fresh after the observations and completions.

\begin{lemma}[Uniform Gaussian averages]\label{lem:uniform}
Take $m'$ independent standard normal rows in $d\ge1$ orthonormal coordinates with $w=m'/d$ sufficiently large. Except with probability $\exp(-\Omega(dw^{1/5}))$, simultaneously
\begin{equation}\label{eq:uniform}
 |(\E_{\emp}-\E)\one_{\mathcal A} L_1 L_2|\le Cw^{-1/3},
 \qquad \E_{\emp}\one_{\mathcal I} L_1^2\le C(s\log w+w^{-1/3}).
\end{equation}
Here $L_1,L_2$ are affine forms of coefficient norm at most one including the constant, $\mathcal A$ uses a bounded number of affine sign tests, and $\mathcal I$ is any subset of fraction $s$.
\end{lemma}
\begin{proof}
Normalize nonconstant sign tests to unit normals. Use nets of mesh $w^{-3}$ and log size $O(d\log w)$, initially restricting thresholds to $[-w,w]$. On each net test an error $w^{-2/5}$ has probability at most $2\exp(-cdw^{1/5})$ by exponential Markov, since the centered products have uniform exponential tails and log moment generating functions $O(t^2)$ near zero. Include unrestricted squares, counts on strips of width $w^{-1}$ about net hyperplanes, and squares on $|L_1|>C\sqrt{\log w}$ for large $C$. The union bound retains the stated exponent.

Unrestricted squares bound the empirical second-moment operator by a constant by approximation of a maximizing vector. Moving off the net therefore costs $O(w^{-3})$ in root mean square. A fraction at most $O(w^{-2/5})$ of signs can change by the strip counts and Markov's inequality off the strips. More distant thresholds may be replaced by constants at the same cost. On any fraction $s$, each net square contributes at most $C^2s\log w+O(w^{-2/5})$ by the tail tests, also giving the second claim off the net. Cauchy--Schwarz bounds the cost of changing signs and coefficients in the products by $O(w^{-2/5}\log w)$. Gaussian tails give the population analogues, proving the first claim.
\end{proof}

\topic{Uses of uniformity}
Apply the lemma to the rows of $\sqrt d H$, so $Hv$ has coefficient norm $|v|$. Up to two independent Gaussian coordinates may be added, changing $w$ by a bounded factor. For a fixed number of arrays with $m'\ge P^{40}$ rows the error is below $P^{-10}$ even over $4^n$ tests by a union bound, since $n\le P^{.001}$ for sufficiently large $p$. The maximum of $4^n m^{O(1)}$ individual standard normal magnitudes is at most $P^{.001}$ with high probability. For a list fixed before a fresh block in \eqref{eq:fresh}, choose an orthonormal basis of each pair's residual span. Before left projection the fresh columns are independent of the saved arrays. Apply the joint estimate before fitting coefficients and union bound over pairs. This argument allows singular covariances.

Finally, suppose a reading is linear on a bounded number of sign regions with coefficient norm bounded above and away from zero on each. A perturbation of empirical norm at most $P^{-c}$ changes the gate only on a fraction $O(P^{-c'})$ of rows for some $c'>0$. Apply \eqref{eq:uniform} on a strip of width $P^{-c/2}$ and Markov's inequality outside it. The second estimate of \eqref{eq:uniform} then bounds the operator cost of flipping these gates before a Gaussian matrix by $O(P^{-c''})$, also for augmented matrices with bounded right factors.

\section{The two pilot updates}\label{app:passes}
We prove Lemma~\ref{lem:pilot}. Expose the forward and backward passes on $a$, then those on $b$. Before orthogonalization the four directions in \eqref{eq:completion} are $A_{i-1},D_i^0,B_{i-1},D_i$ with $D_*^1$ in the last position at $*$. Write $Z_i^0,E_{i-1}^0,Z_i^1,E_{i-1}^1$ for the independent normal arrays, and $G_i$ for the completion. The previous index at $*$ is $J$.

\topic{The first adjoint}
Since $Z_i^0=H_i\bar A_{i-1}$, the fixed-array estimates give $|A_i|=1+O(P^{-8})$. The arrays $Z_*^0,u^0$ are independent standard normals. Chebyshev's inequality and a union bound near zero give, with high probability,
\begin{equation}\label{eq:marks}
 W_0^2=\tfrac12+O(q^{-1/4}),\qquad
 W_+^2=\tfrac14+O(q^{-1/4}),\qquad
 q^{-2}\le |u_j^0|\le q,\qquad |u^0|\le2 .
\end{equation}
The first oriented gain is $\lambda_0=1/2+O(P^{-8})$ because the initial score is $\tau\sqrt q\ip{u^0}{[H_*A_J]_+}$. Let $w_*=q/m$ and set
\[
 Y_J^0=\sqrt{w_*}H_*^*D_*^0,\qquad
 D_i^0=\sqrt2\one_{\{Z_i^0>0\}}Y_i^0,\qquad
 Y_{i-1}^0=\sqrt{w_i}H_i^*D_i^0.
\]
Backpropagating \eqref{eq:normalized} gives
\begin{equation}\label{eq:first}
\begin{aligned}
 H_i'&=H_i+\lambda_0 e_i D_i^0 A_{i-1}^*,&
 e_i&=\sqrt{\gamma m_i/m}/w_i,\\
 H_*'&=H_*+\bs\lambda_0 D_*^0 A_J^*,&
 u'&=u^0+(\gamma/\bs)\lambda_0[H_*A_J]_+ .
\end{aligned}
\end{equation}
Indeed, the backward scaling relative to $Y_i^0$ is the product of $1/(\bs\sqrt{w_*})=1/\sqrt\gamma$ and $\prod_{j=i+1}^J w_j^{-1/2}=\sqrt{m_i/m}$. By \eqref{eq:completion} and homogeneity,
\begin{equation}\label{eq:adjfirst}
 Y_i^0=c_i' A_i+|D_{i+1}^0|E_i^0,\qquad
 \ip{Y_i^0}{A_i}=\sqrt{q/m_i}\ip{D_*^0}{H_* A_J}.
\end{equation}
Here $J+1$ means $*$, and $c_i'$ absorbs the projection of $E_i^0$. The estimates $\ip{E_i^0}{A_i}=O(P^{-10})$ and $|\sqrt2\one_{\{Z_i^0>0\}}E_i^0|=1+O(P^{-10})$ follow from Appendix~\ref{app:gauss}. Adding errors over the layers gives $c_i'=O(P^{-8})$ and $|D_i^0|=W_0+O(P^{-8})$.

\topic{Forward values and their derivatives}
With $V=B_{i-1}$, $t=\ip{\bar A_{i-1}}V/|V|$, the second right observation gives
\begin{equation}\label{eq:bpass}
 \wt Z_i=|V|(tZ_i^0+\sqrt{1-t^2}Z_i^1)+d_i' D_i^0,\qquad
 d_i'=\lambda_0 e_i\ip{A_{i-1}}V+O(|V|/\sqrt{w_i}).
\end{equation}
The correction to $Z_i^1$ lies along $D_i^0$. At a collinear input the $Z_i^1$ term is zero. Use $e_*=\bs$ at $*$. For $i\le J$ the augmented matrix $(\sqrt{m_{i-1}}H_i,E_i^0,E_i^1)$ has independent standard normal entries. Each completed adjoint array from layer $i+1$ has this conditional law even given the entire $H_i$ and earlier observations by Lemma~\ref{lem:completion}.

For $T_i(V)=\sqrt2[H_i'V]_+$, hold the first update fixed. At $B_{i-1}$ the following approximation holds both in value and in the prescribed gradient in $V$,
\begin{equation}\label{eq:grad}
 \big(\ip{\bar A_i}{T_i(V)},|T_i(V)|\big)\simeq
 |V|\begin{cases}
 (S_\eps(t),D_\eps(t))&i=J-1,\\
 (\psi(t),1)&\text{otherwise}.
 \end{cases}
\end{equation}
To see this, $w_J=\gamma/w_{J-1}^2$ up to rounding gives $e_{J-1}\simeq1$, $e_J=O(P^{-.48})$, $e_{\ii}\asymp P^{.005-.57}$. Earlier $e_i=O(P^{.005-.57/2}/w_i)$, hence $e_i=O(P^{-.5})$ through $\ii$. From \eqref{eq:adjfirst},
\[
 H_i'\simeq H_i+\one_{\{i=J-1\}}\eps\one_{\{Z_i^0>0\}}E_i^0\bar A_{i-1}^*
\]
in operator norm. The gated operators satisfy the same comparison by the last estimate of Appendix~\ref{app:gauss}. On either half of the old gate the Gaussian reading on a unit input has variance at least one before restriction. For the pairing and squared norm, values and directional derivatives are averages of products of linear readings on sign regions. Lemma~\ref{lem:uniform} gives the Gaussian expectations uniformly in unit test directions. Differentiation uses the Lipschitz hinge and the zero probability of Gaussian ties. This proves \eqref{eq:grad}. Symmetry gives $\nm{DT_i}\le1+O(P^{-c'})$ except at tilt, where it is bounded, since a centered Gaussian half-space retains half of every second moment.

Induct using $|\psi'|\le1$ to obtain, simultaneously for every $b$ including $a$, $|B_i|\simeq1$ and $\ip{\bar A_i}{\bar B_i}\simeq\psi_i(z_{ab})$ through $\ii$. The last two layers give
\begin{equation}\label{eq:pilotcorr}
\begin{aligned}
 (\ip{\bar A_{J-1}}{B_{J-1}},|B_{J-1}|)&\simeq (S_\eps(c),D_\eps(c)),\\
 (\ip{\bar A_J}{B_J},|B_J|)&\simeq (F_\eps(c),D_\eps(c)).
\end{aligned}
\end{equation}
The two correlations are in compact subintervals of $(0,1)$ by \eqref{eq:perturbed} and $\psi(t)<1$ for $t<1$.

\topic{Saturation and the actual switch}
Applying \eqref{eq:uniform} to the $m$ rows of $\sqrt{w_*}H_*^*$ gives $\nm{H_*/\bs}=O(P^{-1/2})$. Hence in empirical norm
\[
 \wt Z_*/\bs=\lambda_0\ip{A_J}{B_J}D_*^0+O(P^{-1/2}).
\]
On $I_a$ the second gate tests $u^0>0$ exactly by \eqref{eq:marks}, since the maximum error is $O(\sqrt qP^{-1/2})$. The oriented score after one update satisfies
\begin{equation}\label{eq:saturated}
 f_1(b)/\fs=\ip{u'}{[\wt Z_*/\bs]_+}\simeq \xi_*:=W_+^2 F_\eps(c)/2 .
\end{equation}
The estimates on $(H_i,E_i^0)$ are uniform in the test directions, so the entire cube is covered without an event depending on a second pass.

In the unit ball about the first state in normalized coordinates, the matrices and output vector have bounded operator or vector norm by \eqref{eq:first}. Telescoping the forward and backward products and using $\hs{vx^*}=|v||x|$ bounds the unit-gain increments in \eqref{eq:normalized}, and their Lipschitz constants for fixed gates, by $\gamma JC^{2J}=m^{o(1)}$. Scores and preactivation coordinates remain Lipschitz across gates, with an extra factor at most $\max(\fs,\sqrt m,\sqrt q\bs)$. Thus $m$ bounds these constants. By \eqref{eq:saturated} all oriented scores stay in $[c\fs,C\fs]$ within radius $m^{-4}$. Even $T$ matching steps move at most $m^2 e^{-c\fs}\ll m^{-4}$, proving the prefix assertion by induction.

For a prescribed $b\ne a$, with high probability every preactivation there at the first state has modulus above $m^{-2}$. At layer one the initial readings have modulus above $m_1^{-2}$ with high probability even for $b=-a$, and \eqref{eq:first} changes them by less than any inverse polynomial in $N$ since $m_1$ is polynomial and $m$ superpolynomial. At $i\ge2$ the fresh direction in \eqref{eq:bpass} has coefficient at least $N^{-C}$ by \eqref{eq:angles} and \eqref{eq:pilotcorr}. Its normal is projected off $D_i^0$, yet each coordinate retains variance at least $1/2$ by the large widths and the fixed-array maximum bounds. At $*$ there is no variance loss off $I_a$, and on $I_a$ we have the sign estimate above. The union of the remaining Gaussian strip events costs $O(JmN^C m^{-2})=m^{-1+o(1)}$. Therefore gates on $b$ agree throughout the small ball. The actual switch gain differs from $-1$ by at most $e^{-c\fs}$. The state error after that update is at most $((1+m)m^2+m)e^{-c\fs}\le m^{-4}$, as asserted.

\topic{The second adjoint}
Since $\gamma\xi_*=P\Lambda$, define
\[
 Y_J=(H_*')^*D_*^1/(\bs\xi_*),\qquad
 D_i=\sqrt2\one_{\{\wt Z_i>0\}}Y_i,\qquad Y_{i-1}=(H_i')^*D_i .
\]
Equation~\eqref{eq:normalized} gives \eqref{eq:hat} and \eqref{eq:hatlast} exactly. By homogeneity $\ip{Y_i}{B_i}$ is constant and $\simeq1$ by \eqref{eq:saturated}. Also $Y_J\simeq A_J/F_\eps(c)$ since $\ip{D_*^0}{D_*^1}\simeq W_+^2$ and $\nm{H_*/\bs}=O(P^{-1/2})$. The product of the derivative bounds after \eqref{eq:grad} is bounded, so $|Y_i|,|D_i|=O(1)$. The radial pairing with $\wt Z_i$ gives $|D_i|\gtrsim1$.

For $1\le i<J$ expand $D_{i+1}$ along the two observed left directions in \eqref{eq:completion}. All projection terms and the first update at $i+1$ have right vectors in the $A_i,B_i$ plane. Hence
\begin{equation}\label{eq:second}
 Y_i=\beta_i A_i+Q_i B_i+
 \frac{\alpha_{i0} E_i^0+\alpha_{i1}E_i^1}{\sqrt{w_{i+1}}},
 \qquad\alpha_{i0}^2+\alpha_{i1}^2=|D_{i+1}|^2 .
\end{equation}
This proves \eqref{eq:adjrow}. The noise norm is $O(P^{-c'})$, so $|\beta_i|+|Q_i|\le N^C$ by \eqref{eq:angles} and \eqref{eq:pilotcorr}.

To evaluate the coefficients, start with $\beta_J=1/F_\eps(c)$ and $Q_J=0$ up to $O(P^{-c'})$. Test $Y_{i-1}=DT_i(B_{i-1})^*Y_i$ against $\bar A_{i-1}-t\bar B_{i-1}$ for $i=J,\ldots,2$. This removes the radial component. The derivative of $|V|G(\ip{\bar A_{i-1}}V/|V|)$ along this direction is $(1-t^2)G'(t)$. Divide by $1-t^2\ge N^{-C}$ in \eqref{eq:grad} to get
\[
 \beta_{i-1}\simeq
 \begin{cases}
 \beta_i S_\eps'(t)+Q_i|B_i|D_\eps'(t)&i=J-1,\\
 \beta_i p_0(t)&\text{otherwise}.
 \end{cases}
\]
Here $Q_i|B_i|^2\simeq1-\beta_i\ip{A_i}{B_i}$. Replacing correlations by their predictions costs $O(P^{-c'})$ by the half-H\"older continuity of the derivatives. With $r=S_\eps(c)/D_\eps(c)$, this gives $\beta_{J-1}\simeq p_0(r)/F_\eps(c)$ and $Q_{J-1}\simeq\sqrt{1-r^2}/(\pi D_\eps(c)F_\eps(c))$, both bounded below. The next step gives $F_\eps'(c)/F_\eps(c)$. Earlier errors only add since $0\le p_0\le1$, proving \eqref{eq:coeff}. From entry through $\ii$ there are $O(pq)$ factors at angles $O(1/M)$, with $M=p^3q$. Thus $Q_i^\circ=Q^\circ+O(p^{-2})+o(1)$ with an absolute constant in $O(p^{-2})$, and both plane coefficients have absolute positive lower bounds.

Finally for $I=\one_{\{\wt Z_i>0\}}$, $|IA_i|^2\simeq M_2(\cos\varphi_i)$ by \eqref{eq:uniform} and the small first gate change through $\ii$. Since $IB_i=B_i$, squaring $\sqrt2 IY_i$ in \eqref{eq:second} and using $Q_i^\circ+\beta_i^\circ\cos\varphi_{i+1}=1$ gives \eqref{eq:adjnorm}. Here $\psi(t)^2\le M_2(t)\le1$ by Cauchy--Schwarz and the gate. This finishes Lemma~\ref{lem:pilot}.

\section{Moments on the rows active at the second pilot}\label{app:strip}
We prove Lemma~\ref{lem:layer}, including the perturbation bounds used in Section~\ref{sec:training}. At a layer from entry through tilt write
\[
 G=H_i,\quad Z_a=G\bar A_{i-1},\quad Z=G\bar B_{i-1},\quad
 L=GU,\quad j=j_i,\quad c=c_i.
\]
Here $G$ denotes the initial matrix itself. Let $\varphi_0$ be the actual angle between $A_{i-1},B_{i-1}$. By \eqref{eq:powers} either $j=c$ on $\AAmp$ or $c\ge3j/2$. After entry $t=O(P^{-.005})$ by \eqref{eq:coords}. Then $L^\perp=(L-tZ)/\sqrt{1-t^2}$ differs from $L$ by $O(t)$ in empirical norm and is independent of $Z$ in the Gaussian integral.

\topic{The surviving strip}
Use $\sigma,\xi_0$ from Lemma~\ref{lem:layer}, put $s=\sigma P^{-j}$, and take $L_*=L^\perp$ on $\AAmp$, $L_*=-E$ otherwise. Allow $G'=H_i'+F$ in \eqref{eq:Y} with $\nm F\le P^{-.2}$. With $T_+=Y_+/(\sqrt2 P^c s)$, equation~\eqref{eq:adjrow} gives on $\wt Z_i>0$
\begin{align*}
 T_+&=\left[L_*+e-\frac{2\Lambda}{s}\big(Q_i\wt Z_i+\beta_i|A_{i-1}|[Z_a]_+\big)\right]_+,\\
 e&=\begin{cases}
 G'U-L^\perp-(\Lambda/s)\sqrt{2/w_{i+1}}\,|D_{i+1}|E &\text{on }\AAmp,\\
 P^{j-c}G'z/\sigma &\text{otherwise}.
 \end{cases}
\end{align*}
Off $\AAmp$, $|e|=O(\sqrt s)$ since $c\ge3j/2$. On $\AAmp$ we have $|e|=O(s)$ since $j=.0025$, $a_{i+1}\ge.01$ and $\nm{G'-G}=O(P^{-.2})$. Let $I_+$ be the union of the supports of $T_+$ with and without $e$. We claim
\begin{equation}\label{eq:support}
 |I_+B_i|\le Cs^{3/2},\qquad
 \nm{I_+G'}\le
 \begin{cases} C\sqrt s &\text{on }\AAmp,\\
 CP^{-c'} &\text{otherwise}
 \end{cases}
\end{equation}
for an absolute $c'>0$. These support bounds require only $|z|\asymp1$, without a restriction on $\xi$.

For one or two linear readings $R=(R_1,\ldots,R_k)$ of a standard normal vector $D$ in bounded dimension, and fixed $d\ge0$,
\[
 \E (1+|D|_2)^d\one_{\{\nm R_\infty\le Cs(1+|D|_2)\}}
 \le C_d s^k/\sqrt{\det\operatorname{Cov}R}.
\]
Indeed on $\ell\le |D|_2<\ell+1$ the density is $O(e^{-\ell^2/4})$ times the density for doubled variance. Bound the latter marginal density of $R$ by its maximum and sum over $\ell$. Only the span of the readings is needed.

On $I_+$ either $0<\wt Z_i\le Cs(1+|L_*|)$ or $|e|\ge1$ and $0<\wt Z_i\le Cs|e|$. In the first strip apply \eqref{eq:uniform} before fitting coefficients. On $\AAmp$ use $G,E_i^0,E_i^1$ with $\wt Z_i=|B_{i-1}|Z+\lambda_0 e_i\ip{A_{i-1}}{B_{i-1}}D_i^0$. Elsewhere use \eqref{eq:bpass} with the fixed arrays $Z_i^0,Z_i^1,E_i^0,E_i^1$. On each half defined by $Z_a$, the coefficient norm of $\wt Z_i$ is bounded above and below. The one-reading estimate bounds the mass and restricted second moments of bounded-coefficient readings by $O(s)$. The empirical errors are negligible by $a_i=.57$ on $\AAmp$ and the fixed-array estimate elsewhere.

The first strip contributes $O(s^3)$ to $|I_+B_i|^2$. The other contributes at most $Cs^2|e|^2=O(s^3)$. The support fraction is $O(s)$, so the subset estimate in \eqref{eq:uniform} yields the operator bound, including the first change by \eqref{eq:adjfirst}. On $\AAmp$ the strip estimate applies to arbitrary unit readings, and the exceptional fraction is $O(s^2)$ by the stronger bound on $e$. This gives the sharper rate in \eqref{eq:support}, with absolute constants whenever $|z|$ has an absolute positive lower bound.

\topic{The two moments}
Set $F=0$. Dividing the two left sides of \eqref{eq:stripmoments} by $\sigma^3$ yields
\[
 2s^{-2}\E_{\emp}\wt Z_iT_+,\qquad 2s^{-1}\E_{\emp}T_+^2 .
\]
We may drop $e$ in both expressions. Off $\AAmp$ the restricted operator estimate gives $|I_+e|/\sqrt s\simeq0$, and on $\AAmp$ this follows from $|e|=O(s)$. Use the Lipschitz hinge, \eqref{eq:support}, and $|T_+|=O(\sqrt s)$ without $e$ by the strip calculation. Passing to Gaussian expectations costs $O(s^{-3}w_i^{-1/3})$ on $\AAmp$ and $O(s^{-3}P^{-10})$ elsewhere, since the linear coefficients of $T_+$ are $O(s^{-1})$.

On $Z_a>0$ both $0<\wt Z_i,Z_a\le Cs|L_*|$ are necessary for a nonzero integrand. Both scaled integrands are $O(L_*^2/s)$ there. The two-reading estimate bounds their contribution by $O(s/\sin\varphi_0)$, negligible by \eqref{eq:angles}. Indeed $\wt Z_i$ has a normal component of size $|B_{i-1}|\sin\varphi_0$ independent of $Z_a,E_i^0,E_i^1$.

On $Z_a<0$ the correction along $D_i^0$ vanishes. Write the Gaussian readings as $\wt Z_i=|B_{i-1}|Z$ and $Z_a=Z\cos\varphi_0+N_1\sin\varphi_0$, with $Z,N_1$ independent standard normals. Extend the formula on $Z_a<0$ to $N_1<0$. On the extra region both $0<Z,Z_a\le Cs|L_*|$ are necessary, giving the same negligible contribution. The pair $(L_*,N_1)$ is independent of $Z$, with correlation $u_*=\xi_0/\sqrt{1-t^2}\simeq\xi_0$ on $\AAmp$ and zero otherwise.

Put $a=Q_i\Lambda$, $y=\wt Z_i/s$ and $T=[L_*-2ay]_+$. Its support satisfies $0<y\le C[L_*]_+$. Replacing the density of $Z$ by its value at zero costs $O(s^2)$ by the finite fifth moment. Direct integration gives
\[
 \int_0^\infty(yT,T^2)\,dy=\frac{[L_*]_+^3}{24a^2}(1,4a).
\]
The two scaled moments therefore equal, up to $O(P^{-c'})$,
\[
 \frac{(1,4a)}{|B_{i-1}|a^2}\,
 \frac{\E\one_{\{N_1<0\}}[L_*]_+^3}{12\sqrt{2\pi}}.
\]
By polar coordinates the last fraction is
$(16\pi)^{-1}\int_{-\pi/2}^{\arccos u_*-\pi/2}\cos^3 x\,dx=H(u_*)$,
since the third radial moment is $3\sqrt{\pi/2}$. Using $|B_{i-1}|\simeq1$ gives \eqref{eq:stripmoments}.

\topic{The complementary rows and distances}
Let $I$ be the gate of $G'z-\Lambda P^cD_i$ and $I_0=\one_{\{Z<0,L>0\}}$. Through $\ii$, uniformly for \eqref{eq:coords} with $|z|\asymp1$,
\[
 IG'\simeq\one_{\{\wt Z_i\le0\}}IG'\simeq I_0G
\]
in operator norm. The first comparison is \eqref{eq:support}. For the second, the shift vanishes on this half and $\nm{H_i'-G}=O(P^{-.5})$. Use the gate perturbation argument of Appendix~\ref{app:gauss} for both signs. Applying the negative-half operator to $\sqrt2 U$ and using \eqref{eq:uniform} gives squared norm $M_2(-t)$ and pairing $\RR_{\varphi_0}(\ip{\bar A_{i-1}}U,t)$ with $\bar A_i$ up to $O(P^{-c'})$. Substitute nominal angles by \eqref{eq:R}, the square-root modulus of $\arccos$, and \eqref{eq:angles}. The entry triple is feasible because $\psi$ preserves correlation matrices by its Gaussian representation. After entry we may replace $L$ by $L^\perp$, whose correlation with $Z_a$ is $\sin\varphi_0\,\xi/\sqrt{1-t^2}\simeq\sin\varphi\,\xi$.

On the positive half the squared norm contribution in $Y/|z|$ is
$P^{2c-3j}(4Q_i\Lambda g+O(P^{-c'}))/\omega$. Its pairing with the old $a$ direction is $O(P^{-c''})$ through $\ii$ by the subset bound on the live rows, even after division by $\sin\varphi^+$. Projecting the old $a$ direction off the old $b$ vector contributes only $O(P^{-c''})$ since $t^+$ is that small. This proves \eqref{eq:recur} and the entry rule, with $g,r$ bounded above and away from zero.

For $v\perp B_{i-1}$ after entry,
\begin{equation}\label{eq:sector}
 |\sqrt2 IG'v|^2\simeq|\sqrt2 I_0Gv|^2\simeq |v|^2/2
\end{equation}
with errors relative to $|v|^2$. The first comparison holds on $\AAmp,\CC$. The second includes the tilt. Indeed, after replacing $L$ by $L^\perp$, $Z$ is independent of the other readings in the Gaussian integral. The two signs retain a quarter of the second moment of $Gv$ by symmetry. Apply \eqref{eq:uniform}. Imposing also $Z_a<0$ loses at most $O(h_0)|v|^2$ since the old signs disagree on sectors of angle $O(h_0)$, by polar integration in their plane.

Finally the segment from $z$ to $\wt z$ has constant projection on $B_{i-1}$ and norm bounded above and below by nonnegativity. The shift is constant along it. Integrating \eqref{eq:sector} on this piecewise linear path proves \eqref{eq:contract} and completes Lemma~\ref{lem:layer}.

\clearpage
\phantomsection

\end{document}